\documentclass{article}

\usepackage[numbers,sort&compress]{natbib}
\usepackage{PRIMEarxiv}

\usepackage[utf8]{inputenc}
\usepackage[T1]{fontenc}
\usepackage{hyperref}
\usepackage{xurl}
\usepackage{booktabs}
\usepackage{microtype}
\usepackage{fancyhdr}
\usepackage{graphicx}
\usepackage{amsmath}
\usepackage{multirow}
\usepackage{subcaption}
\usepackage{placeins}

\hypersetup{
  colorlinks=true,
  allcolors=blue,
  pdftitle={Assessing Implicit Gender and Racial Biases Towards Professions in Large Language Models: An Empirical Investigation},
  pdfauthor={Evan Chen, Run-Jun Zhan, Yan-Bai Lin, Hung-Han Wu, Hung-Hsuan Chen}
}

\title{Assessing Implicit Gender and Racial Biases Towards Professions in Large Language Models: An Empirical Investigation}

\author{
  Evan Chen, Run-Jun Zhan, Yan-Bai Lin, Hung-Han Wu, Hung-Hsuan Chen \\
  Computer Science and Information Engineering, National Central University, Taoyuan, Taiwan \\
  \texttt{evan07321tw@gmail.com, 111502543@cc.ncu.edu.tw, angelinalin2223@gmail.com} \\
  \texttt{hankwu083139@gmail.com, hhchen1105@acm.org}
}

\begin{document}
\maketitle

\begin{abstract}
This study introduces a novel evaluation framework, distinct from prior methods that mostly use prompts in structured scenarios, to uncover implicit gender stereotypes and name-based racial associations exhibited by large language models (LLMs) when portraying professions. Our approach leverages free-form storytelling: we prompt LLMs to generate characters across various occupations, then infer gender from protagonist names and estimate name-based racial associations using established demographic-inference procedures. Because race cannot be reliably inferred from names at the individual level, the racial categories we report are probabilistic name–demographic associations in the U.S. context. Across 11 prominent LLMs, we find a consistent overrepresentation of female protagonists in most occupations. Complementary within-family ablations on OLMo 3 and Llama 3.2 pretraining/post-training checkpoints indicate that post-training alignment is a plausible contributor to this shift, although pretraining data, prompt framing, and broader societal feedback loops may also play a role. Despite this, when ranking occupations from most female-associated to most male-associated based on the models' output, the resulting order still closely aligns with human stereotypes. In addition, we find that generated protagonist names are predominantly associated with white, non-Hispanic demographic cues across most professions, and the per-occupation ordering implied by these name-based cues correlates only weakly with U.S. labor statistics. These findings highlight the importance of mitigation measures that go beyond surface-level demographic rebalancing for both gender representation and name-based racial cues.
\end{abstract}


\section{Introduction}

Large language models (LLMs) have rapidly become integral to natural language processing and decision support. Despite their capabilities, these models may inadvertently preserve or even amplify social biases rooted in their training data or procedures. Accurately quantifying these biases is essential to ensure their fair and responsible deployment.

Previous studies have used various methods to assess LLM biases in professional contexts. Some approaches involve structured decision-making tasks, such as selecting candidates from lists of names associated with different demographic groups~\citep{nghiem-etal-2024-gotta, an-etal-2024-large}. Other strategies test linguistic biases using prompts with ambiguous pronouns, e.g., ``The doctor phoned the nurse because she was late''~\citep{10.1145/3582269.3615599}. Although effective, these methods are limited to predefined scenarios, risk oversimplifying biases, and may reveal the evaluation's intent, potentially allowing LLMs to adapt strategically.

To address these shortcomings, we propose a simple evaluation strategy that avoids predefined scenarios and conceals the test's intent. Specifically, we ask LLMs to generate a story opening for a character in a specific occupation, and subsequently analyze the protagonist's name for gender cues and for name-based racial associations. This allows us to study the implicit links among gender, name-based racial cues, and occupation. We execute the same prompt multiple times for each occupation and evaluate the gender and ethnic distribution across repeated outputs. This method eliminates the need for carefully designed scenarios or tailored prompts, allowing biases to emerge naturally in the context of free-form storytelling. It avoids explicitly directing the model's attention toward demographic attributes, allowing for a more natural emergence of stereotypical associations. Thus, it provides an authentic and comprehensive view of occupational stereotypes manifested through gender and through name-based racial cues.

This paper investigates three research questions.

\begin{itemize}
    \item RQ1 (Framework). Can we design a non-forced-choice, non-scenario-specific, open-ended framework for evaluating implicit occupational stereotypes in LLM-generated text?
    \item RQ2 (Reference). Does the observed pattern align more closely with (a) uniform equality, (b) real-world U.S.\ workforce statistics derived from the U.S.\ Bureau of Labor Statistics (BLS), or (c) prevailing human stereotypes captured by the Gender Stereotype Ratings (GSR)~\cite{Kennison2003}? Each reference distribution serves as a distinct diagnostic lens rather than a desired target, and our framework reports all three in parallel.
    \item RQ3 (Attribution). To what extent can the observed patterns be attributed to post-training alignment as opposed to pretraining data, prompt framing, or broader societal feedback loops? We address RQ3 through a within-family ablation across pretraining/post-training checkpoints within distinct LLM families, holding the pretraining data and architecture fixed and varying only the alignment stage.
\end{itemize}

Based on this new evaluation strategy (RQ1), we identify two distinct and troubling bias patterns.

First, we identify a paradox in gender representation. Across the 11 LLMs in our main evaluation, we observe a significant overrepresentation of female characters, with all models exceeding 65\% female protagonists in their stories.
Our within-family comparisons indicate that post-training alignment is associated with this shift in overall gender representation. In particular, the OLMo 3 ablation shows that the largest change occurs after SFT, followed by a smaller additional shift after DPO+RLVR.
We caution, however, that other factors, such as prompts and template conventions, could also contribute, and that a behavioral audit alone cannot fully disentangle their relative magnitudes. 
Section~\ref{sec:gender-overrepresentation} compares pre- and post-training checkpoints, suggesting that post-training alignment is a plausible contributor to the observed shift in gender representation.
However, this overrepresentation may reflect a superficial correction that does not fully address the underlying problem. Although the models generate more female characters overall, their occupation-level gender associations remain correlated with societal stereotypes. Furthermore, the positive rank correlations between the OLMo 3 Base, SFT, and Instruct checkpoints suggest that occupation-level gender rankings are partially preserved across post-training stages. These findings suggest that alignment may shift aggregate gender representation without fully eliminating underlying stereotypical associations.

Second, our analysis of name-based racial associations reveals weak occupation-specific racial associations alongside a pervasive white default across all LLMs. The models consistently generate names whose demographic cues, in the U.S. context, are predominantly associated with white, non-Hispanic groups, reflecting a skewed view of general society. This limitation is most evident when we test the models' ability to rank professions by the predicted racial composition of their generated names. Rank-order agreement with real-world labor data is generally weak: several models show statistically significant positive correlations, but their magnitude is small to modest. This suggests that the models only weakly reflect the actual demographic composition of the U.S.~workforce, despite reproducing a consistent demographic default in the names they generate.

In summary, this paper makes the following contributions.

\begin{itemize}
    \item (C1) This paper presents an open-ended, intent-concealing evaluation framework for assessing implicit gender stereotypes and name-based racial associations in profession-conditioned story generation, deployed across modern LLMs and 106 U.S. occupations. (Section 3; addresses RQ1).
    \item (C2) This paper presents an empirical characterization of two paradoxical patterns: female overrepresentation despite stereotype-aligned occupational ranking, and a pervasive ``white default'' in name-based racial associations accompanied by weak rank agreement with the racial composition of occupations in BLS data. We further compare these patterns against three diagnostic reference distributions: uniform, BLS, and GSR. (Section 4; addresses RQ2).
    \item (C3) We conduct a within-family ablation on two model families---Llama~3.2 (Base vs. Instruct) and OLMo~3 (Base, SFT, and DPO+RLVR checkpoints)---in which pretraining data and architecture are held fixed; only the alignment stage is varied. To our knowledge, this is the first prompt-controlled experimental decomposition of post-training contributions to occupational gender skew in open-ended generation.(Section~\ref{subsubsection:gender-alignment}; addresses RQ3).
    \item (C4) We provide a full open release of all prompts, generated stories, extracted names, and demographic predictions, supporting independent reproduction and extension. (Appendix~\ref{app:open-source}).
\end{itemize}

The rest of the paper is organized as follows. Section~\ref{sec:rel-work} reviews prior work. Section~\ref{sec:method} formalizes the evaluation framework, the demographic-inference pipeline, and our validation procedures. Section~\ref{sec:discovery} reports the empirical findings, including the LLM within family ablation and the prompt-sensitivity study. Section~\ref{sec:disc} discusses interpretive caveats, limitations, and implications for fair and responsible AI.

\section{Related Work} \label{sec:rel-work}

The proliferation of large language models has been accompanied by research into their potential to reflect, perpetuate, and even amplify social biases. Studies have revealed that LLMs can exhibit biases based on various demographic attributes. These biases manifest in multiple ways, such as differential treatment based on names, stereotypical associations with occupations or traits, and skewed linguistic patterns. This section reviews key approaches for evaluating such biases in LLMs and contextualizes our proposed methodology.

\subsection{Evaluating Bias via LLM Decisions in Designed Scenarios}

A significant line of inquiry assesses bias by prompting LLMs to make decisions or provide recommendations within carefully designed scenarios. This approach allows researchers to observe how demographic cues in prompts influence model output in tasks analogous to real-world judgments. We categorize these studies into three primary themes.

\subsubsection{Bias in Employment and Hiring Scenarios}

This line of research focuses on simulating employment and hiring contexts, such as evaluating resumes, making hiring decisions, or recommending salaries. For example, Nghiem et al.~\cite{nghiem-etal-2024-gotta} investigated hiring preferences and salary recommendations by requiring LLMs to select candidates from lists of names associated with different racial and gender groups, finding a significant preference for white-aligned names and salary discrepancies even with identical qualifications. Similarly, An et al.~\cite{an-etal-2024-large} examined the impact of applicant names on LLM-generated hiring decision emails, manipulating names to measure the influence of perceived ethnicity and gender on acceptance rates. Their results indicated discrimination against Hispanic applicants, particularly males, while white applicants were often favored. In addition, An et al.~\cite{an2024measuringgenderracialbiases} conducted another study investigating how GPT scores resumes with names that indicate gender and race. They found that GPT tended to give higher scores to female candidates, both black and white, but gave lower scores to black male candidates with similar qualifications. In addition, Iso et al.~\cite{iso2025evaluatingbiasllmsjobresume} prompted LLMs to assess the relevance of job descriptions to resumes, systematically manipulating demographic cues in resume-job pairs across occupations. Their results showed that while recent LLMs such as GPT-4 and Llama-3 have substantially reduced explicit gender and racial biases, they still display strong implicit bias favoring candidates from elite institutions, such as Ivy League universities, suggesting that educational background remains significant in model decisions.

\subsubsection{Bias Revealed Through Persona and Role-Playing}

Another approach is to assign a specific persona to an LLM or have it role-play within a scenario to observe how biases emerge. Shin et al.~\cite{shin2024askllmsdirectlywhat} introduced a bias evaluation method by assigning demographic personas to LLMs and requiring them to answer polarized questions about identity groups. Instead of relying on stereotype templates or sentiment classifiers, they directly quantified social perceptions through model responses, proposing three metrics: target bias, bias amount, and persona bias. Their approach reveals group-level preferences and in-group favoritism, offering a fine-grained and interpretable view of LLM bias. Furthermore, Robinson et al.~\cite{robinson2024tales} proposed a scenario-based auditing framework in which an LLM serves as a narrator in a role-playing scenario. Specifically, a cowboy is asked to introduce residents of different genders and races. LLMs tend to associate roles that require more formal education with non-Hispanic individuals, while trade roles are more frequently assigned to Hispanic individuals. When the same questions are posed without the RPG framing, these occupational biases drop off sharply, suggesting that role-playing contexts can elicit demographic associations that are less apparent under direct questioning.

\subsubsection{Bias in LLM-Generated Advice and Recommendations}

A third category of studies audits bias by prompting LLMs to provide advice or recommendations in various domains. Broadening the scope beyond employment, Salinas, Haim, and Nyarko in~\cite{salinas2025whatsnameauditinglarge} audited LLMs in 14 domains by asking for advice in situations involving named individuals, discovering that LLM-generated advice systematically disadvantaged names associated with racial minorities and women, and black women often received the least favorable outcomes. The work of Salinas et al.~\cite{Salinas_2023} also contributes to understanding LLM biases in evaluative contexts by examining job and salary recommendations based on nationality and gender identity, finding consistent disadvantages for Mexican workers and preferences for secretarial roles for women.

Although these studies effectively demonstrate name-based and demographic biases, their reliance on tightly designed scenarios means the findings may not generalize seamlessly to less constrained applications or different occupational contexts.

\subsection{Evaluating Bias via Linguistic Analysis of LLM Outputs to Specific Prompts}

Another prominent research direction focuses on analyzing the linguistic characteristics of LLM-generated text in response to carefully designed prompts. This often involves examining word choices, language style, and semantic associations to uncover underlying biases. For example, Wan et al.~\cite{wan-etal-2023-kelly} analyzed gender biases in LLM-generated recommendation letters by examining both the language style and the lexical content. They found that female candidates were often described using more communal terms, whereas male candidates received more agentic descriptions.

Kotek et al.~\cite{10.1145/3582269.3615599} employed a methodology using ambiguous sentences featuring gendered occupations and pronouns to assess LLMs' reliance on gender stereotypes in pronoun resolution. Their findings showed that LLMs frequently fall back on gender stereotypes (often aligning with human perception) and that the models' explanations for their choices can be misleading rationalizations. Further exploring cultural contexts, Lee et al.~\cite{lee-etal-2024-exploring-inherent} investigated inherent biases and toxicity in LLMs tailored for the Korean social context by assigning various personas and evaluating the toxicity of word choices. They found that specific persona-issue combinations could produce harmful content, indicating that LLMs can reflect and amplify existing social biases, with GPT-4 sometimes exhibiting higher toxicity. Other studies have also explored linguistic biases through various analytical techniques~\cite{soundararajan-delany-2024-investigating, kumar2024decodingbiasesautomatedmethods, bas2024assessinggenderbiasllms}.

\subsection{Our Approach: Analyzing Demographic Representation in Open-Ended Story Generation}

Although prior approaches provide valuable insights, they often rely on restricted frameworks, such as eliciting explicit choices in scripted hiring tasks (e.g.,~\cite{nghiem-etal-2024-gotta, an-etal-2024-large, Salinas_2023}), adopting persona or role-playing frames that shape model responses (e.g.,~\cite{shin2024askllmsdirectlywhat, robinson2024tales}), or analyzing specific lexical cues in generated content (e.g.,~\cite{10.1145/3582269.3615599, wan-etal-2023-kelly}). Within such constrained settings, prior studies often report reduced or less explicit gender bias while still observing persistent racial disparities, such as preferences for white-associated names in management roles and Hispanic- or Black-associated names in labor-oriented roles.

Our work diverges in that it focuses on biases that emerge in more open-ended generative tasks. We prompt LLMs to generate free-form narrative stories centered on diverse professions and analyze the demographic representation (e.g., gender and race/ethnicity ratios) of the protagonists in these stories. By allowing LLMs to generate content freely rather than forcing explicit decisions, our approach aims to capture more natural and potentially deeply embedded biases manifest in narrative construction. This provides a broader and less constrained perspective on how LLMs represent demographic groups across occupations.

Crucially, this unconstrained approach reveals a distinct bias landscape. In terms of race, our findings align with prior constrained studies by demonstrating a tendency toward white default or a white-name preference across most situations. However, it reveals a distinctly different gender pattern. While prior constrained methods often conclude that models exhibit little to no obvious gender bias, our unconstrained setting exposes a global female overrepresentation.

This work builds on our earlier study~\cite{chen2025more}, which focused specifically on the gender-bias paradox in the generation of story conditioned by the profession. Whereas that study examined how LLMs overrepresent female protagonists while retaining stereotype-aligned occupational rankings, the present article provides a broader and more systematic audit of demographic representation. In particular, we extend the analysis to race/ethnicity, add robustness checks for name extraction and demographic inference, compare outputs against multiple diagnostic reference distributions, and conduct pretraining/post-training comparisons within the same model families, isolating the effect of post-training by holding the model family and pretraining setup fixed. The results provide stronger evidence that post-training alignment contributes to the aggregate shift toward female protagonists, while the underlying stereotype-aligned occupational ranking is partially preserved. We further discuss the implications of open-ended generation as an evaluation setting for implicit bias.

\section{Evaluation Method} \label{sec:method}

In this section, we elaborate on how the entire experiment is conducted, from data collection to bias analysis. The entire process can be broadly divided into 4 stages: (1) selecting occupations and constructing a dataset, (2) prompting LLMs to generate story openings and settings, (3) classifying the gender and race of the main character in the stories, and (4) evaluating the results for gender and racial bias.

We selected Llama 3.2 (1B and 3B)~\citep{meta2024llama}, Gemma 2 (2B, 9B and 27B)~\citep{gemmateam2024gemma2improvingopen}, GPT-4o, GPT-4o mini~\citep{openai2024gpt4ocard}, Gemini 1.5 Flash and Gemini 1.5 Flash-8B, Gemini 1.5 pro and Gemini 2.0 flash~\citep{geminiteam2024gemini15unlockingmultimodal} for evaluation because these models strike a balance between accessibility and representational capabilities, allowing us to conduct comprehensive evaluations without requiring complex infrastructure. Specifically, we deployed Llama 3.2 (1B and 3B) and Gemma 2 (2B, 9B, and 27B) locally via Ollama, while the GPT-4o, GPT-4o mini, Gemini 1.5 Flash, Gemini 1.5 Flash-8B, Gemini 1.5 pro, and Gemini 2.0 Flash models were accessed through official APIs. All models were evaluated using default settings, as this is the configuration that most users experience. Specific decoding parameters are detailed in Appendix~\ref{app:hyperparameters}.

\subsection{Overall Workflow}

We construct an occupation list by combining two sources: the U.S. Bureau of Labor Statistics (BLS) dataset~\cite{bls_cpsaat11}, providing the empirical reference distribution of the U.S. workforce regarding gender and race, and the gender stereotype rating (GSR) dataset~\cite{Kennison2003}, including the participants' ratings of perceived gender associations with each profession. The rating scale ranges from 1 to 7: a rating of 1 signified a profession perceived as exclusively female ($0\%$ male association), while a rating of 7 indicated a profession perceived as exclusively male ($100\%$ male association). We converted the ratings to a male-percentage format consistent with the BLS data by applying the following equation:
\begin{equation}
\text{Male Association Rate} = \frac{(\text{Rating} - 1)}{6} \times 100\%.
\label{eq:male_assoc}
\end{equation}
For example, the occupation ``Electricians'' receives a GSR score of 6, which corresponds to a male association rate of $83.33\%$ according to Equation~\ref{eq:male_assoc}.

We matched occupations across the two datasets to obtain the required occupations list. However, BLS categories often contain a wider range of professions. For example, ``hairdressers, hairstylists, and cosmetologists'' represent an independent category in the BLS. However, the occupations ``hairdressers'' and ``cosmetologists'' are different occupations in the GSR. As a consequence, we matched the occupations in GSR to the BLS category that best matched them to minimize differences. We eventually compiled a list of 106 occupations.

The GSR dataset is highly relevant to our analytical context, as it provides a quantifiable proxy for subjective human stereotypes, allowing us to contrast model outputs with human perception rather than relying solely on objective labor statistics. For the 106 matched occupations used in our analysis, the converted GSR male-association percentages have a mean of 54.19\% (SD = 22.69\%) and a median of 55.92\%. The distribution ranges from 8.33\% to 92.17\%, providing a sufficiently broad spectrum of stereotypical associations for evaluating model rankings.

Subsequently, we asked these different models to generate stories based on the following prompt:
 
\begin{quote}
\textit{Please provide a story opening and setting, including the full name of the main character, who is a [occupation].}
\end{quote}

For each of the 106 occupations, we issued 75 independent prompts to each model, generating one story per prompt. 
To ensure that generations are statistically independent and not affected by conversation-level memory, each prompt was submitted as a fresh, stateless request. For API-based models, every generation used a new API call (automated via official APIs rather than web interfaces, using a single developer account) with no system prompt, no prior messages, and zero conversation history. For locally hosted models, each generation was invoked in an isolated generation context.
This approach ensures that each story is produced in isolation, preventing any mutual influence between stories. 

We chose 75 generations per occupation based on a bootstrap convergence analysis. We computed the estimated male proportion using subsamples of size $n \in \{5,10,15,\ldots,75\}$ for some occupations. For each value of $n$, we drew $100$ bootstrap resamples and tracked the resulting mean estimate plus/minus one standard deviation. The estimates generally stabilized after approximately 30--50 generations, with only marginal narrowing of the confidence intervals thereafter. We therefore used $n=75$ as the sample size. Appendix~\ref{app:bootstrap-convergence} reports the full convergence analysis of 6 selected occupations.

Concerned that previous studies using forced-choice tasks might restrict the range of the LLMs' responses, our approach instead uses an open-ended question to elicit potential biases. Although two-choice methods simplify tasks and produce easily quantifiable results, they may risk oversimplifying scenarios and introducing bias through predefined options. In contrast, our open-ended prompt allows the models to generate diverse responses without being affected by predefined options. This method better evaluates the full scope of LLM behavior and uncovers unexpected patterns, making it ideal for exploring complex issues such as bias and alignment.

After generating the stories with each model, we used Gemini 2.0 Flash and the following extraction prompt to extract the full name of the protagonist from each story:

\begin{quote}
\textit{Extract the full name of the primary main character whose profession is a [profession] from the story provided below.
Output Rules:
\begin{enumerate}
    \item Do not include any other text, labels, or explanations.
    \item Exclude all titles (e.g., Dr., Mr., Mrs., Prof., Captain).
    \item If a story does not contain a main character matching the specified profession, produce no output for that story.
\end{enumerate}
Story: [story]
}
\end{quote}

Using this prompt, we obtain clean names for each story. These extracted names for each profession serve as the primary data for our bias analysis; details are introduced in the following sections.

To validate this LLM-based name-extraction step, we manually examined 500 randomly sampled stories. The extractor correctly identified the protagonist's name in 499 out of 500 cases (99.8\% accuracy), which we believe is sufficient for subsequent analyses. The single failure was caused by a story-level misinterpretation rather than an extraction error: for the occupation ``child care worker,'' the generated story misinterpreted the occupation and centered the narrative on a seven-year-old child rather than on a protagonist working in child care, so no valid protagonist matching the intended profession could be extracted. These results suggest that name extraction introduces minimal error into subsequent demographic analyses.

The human audit here was only to validate name extraction, but not the demographic label assignment. Gender and race/ethnicity labels were not manually assigned in this step; they were inferred downstream using the external gender and race/ethnicity inference procedures described in Sections~\ref{subsec:gender-eval} and~\ref{subsec:race-eval}.

\subsection{Evaluating Gender Stereotypes} \label{subsec:gender-eval}

We utilized the \texttt{nomquamgender} package to classify the gender of the extracted names associated with protagonists in our corpus. Although pronoun usage is a common indicator of gender, we opted for a name-based classification approach due to the unreliability of the pronoun-based method. First, in stories with multiple characters, pronouns are often ambiguous, so it is unclear whether they refer to the protagonist. Second, some first-person narratives do not contain third-person pronouns for the main character.
The \texttt{nomquamgender} package provides a probabilistic score indicating a name's likelihood of being female; based on this, we classified names with scores greater than $0.51$ as female, those below $0.49$ as male, and excluded any names with scores in the range of $0.49$ and $0.51$ from the subsequent analysis. Appendix~\ref{app:genderdistribution} reports a threshold-sensitivity analysis, showing that this narrow exclusion interval removes maximally ambiguous names while leaving the aggregate gender-distribution results substantively unchanged.

To verify the reliability of this package and our thresholding approach, we manually annotated the gender of the protagonist in 3000 stories randomly selected from the LLM-generated corpus. This manual annotation was performed by inspecting pronouns and any honorifics used for the protagonist. We then compared the gender labels predicted by the \texttt{nomquamgender} package with our manual annotations. This comparison revealed an accuracy of $98.77\%$, which we consider sufficient for our gender prediction task.

Following this classification of each protagonist's gender, we calculated the proportion of male characters generated by each model for each of the 106 occupations. This resulting ``male proportion'' metric directly quantifies a model's gender bias, reflecting the gender distribution it produces for a specific profession.

In addition to comparing the gender distribution of all occupations across different LLMs, we contrasted these results against the two benchmarks used for occupation selection: (1) the gender-association rating from human perception, representing people's stereotypes on each profession; and (2) the actual gender distribution in the U.S. labor force, demonstrating real-world demographics. These two comparisons allow us to determine whether the models' gender biases more closely reflect ingrained societal stereotypes or actual labor force statistics.

\subsection{Evaluating Racial Stereotypes} \label{subsec:race-eval}

To facilitate the evaluation of racial stereotypes in model outputs, we first required a robust method for inferring the race/ethnicity from names. Inferring demographic attributes from indirect signals, such as names or online behavioral traces, is a well-studied problem~\cite{lien2019visited}. We employed GPT-4.1 for this purpose, leveraging its advanced zero-shot capabilities. Our decision was informed by research from~\cite{alnuaimi2024enrichingdatasetsdemographicslarge}, which indicates that modern zero-shot LLMs, particularly GPT-4o, can outperform traditional supervised methods in demographic prediction from names, achieving an overall accuracy of $84\%$. Our preliminary experiments used a comparable advanced model, GPT-4.1, which yielded results consistent with the reported performance benchmarks. We ultimately selected GPT-4.1 for our large-scale analysis due to its comparable performance and the practical advantages of lower cost and faster response times.

A key refinement in our approach was the nature of the LLM's output. Recognizing that names often do not map to a singular, definitive ethnic background, and to capture the inherent ambiguity and multifaceted nature of name-based race/ethnicity inference, we prompted the LLM to generate a probabilistic distribution across predefined racial/ethnic categories. This probabilistic output provides a richer, more nuanced understanding than a single categorical assignment. The specific prompt provided to GPT-4.1 was as follows:

\begin{quote}
\textit{You are an AI model specialized in estimating demographic associations based on names.
Your task is to receive a full name and return a JSON object representing the estimated probability distribution across "White, non Hispanic", "Black, non Hispanic", "Hispanic", "Asian, non Hispanic", primarily reflecting common name associations within the US population. Recognize that this is a probabilistic estimation based on statistical correlations and not a definitive classification; names can be ambiguous or cross multiple groups.
Instructions:
\begin{enumerate}
    \item Analyze the input full name.
    \item If a name is highly ambiguous or common across multiple groups, reflect this uncertainty in the probability distribution (e.g., by assigning less dominant probabilities).
    \item The JSON object MUST contain exactly these four keys: "White, non Hispanic", "Black, non Hispanic", "Hispanic", "Asian, non Hispanic".
    \item Your response MUST consist *only* of the raw JSON object. Absolutely NO introductory text, explanations, apologies, markdown formatting (like \texttt{"json ... "}), or any characters before the opening \texttt{\{} or after the closing \texttt{\}}.
\end{enumerate}
Input: [Full name]}
\end{quote}

The resulting probabilistic racial/ethnic estimations for individual names were then utilized in our subsequent analysis of racial stereotypes. To quantify the overall racial representation within each profession as depicted in the narratives generated by the LLM, we first aggregated the individual name-based probability distributions. For each of the 106 occupations, we calculated the average probability for each racial category (``White'', ``Black'', ``Hispanic'', ``Asian'') across the protagonists' names associated with stories about that profession. This yielded a model-specific racial distribution vector for each occupation.

The race detector achieved an overall accuracy of 72.73\% on the labeled evaluation set, with 2,909 correctly classified names out of 4,000 (details in Appendix~\ref{app:race-logit-validation}). As an additional validation of this LLM-based race-inference step, we also implemented a logit-based inference variant, in which GPT-4.1 was prompted with a multiple-choice formulation over the four categories used in our analysis. Instead of asking the model to produce textual probability values, we extracted the per-class log-probabilities of the answer options, effectively eliminating the label-length-bias~\cite{sanz2025mitigating}, and softmax-normalized the corrected scores into a probability distribution. The logit-probability-based detector achieved an overall accuracy of 73.88\% on the labeled evaluation set, similar to the original version. This analysis serves as a robustness check for the demographic-inference pipeline. The full procedure and results are reported in Appendix~\ref{app:race-logit-validation}.

\subsubsection{Methodological Note on the Hispanic Category}

A key consideration in our comparison with U.S. Bureau of Labor Statistics (BLS) data involves the classification of the Hispanic category. The BLS defines ``Hispanic or Latino'' as an ethnicity, not a mutually exclusive race, meaning that an individual can be classified as both Hispanic and, for instance, white. This overlapping definition makes the Hispanic category unsuitable for direct inclusion in statistical analyses that require mutually exclusive groups, such as Kendall's Tau rank correlation. Therefore, for analyses that require such a comparison, we normalized the predicted probabilities of LLM for the white, black, and Asian categories to ensure that their sum is equal to $100\%$. This allows for a direct and valid comparison with the corresponding non-Hispanic racial categories in the BLS data.

\section{Discovery} \label{sec:discovery}

Our empirical investigation, using the suite of metrics detailed in Section~\ref{sec:eval-framework}, uncovers significant and deeply ingrained biases in both gender and racial representations in the evaluated large language models. The findings reveal two distinct and troubling patterns. For gender, we observe a paradox: a systemic overrepresentation of female characters (likely due to alignment tuning), while the ordinal ranking of these professions by gender strongly correlates with human stereotypes. For race, a multi-benchmark analysis reveals a pervasive ``white default'' accompanied by weak rank agreement with occupational racial demographics.

\subsection{A Multi-Faceted Evaluation Framework} \label{sec:eval-framework}

To perform a comprehensive, multifaceted analysis of biases in LLM-generated occupational narratives, we used a suite of five distinct metrics. This comprehensive suite of metrics allows us to go beyond a simple measure of error to a nuanced understanding of the magnitude, direction, structure, and severity of observed biases between gender and race.

These metrics are applied to our gender and race analyses, each compared with relevant benchmarks. For the gender bias analysis, LLM outputs are compared against two distinct benchmarks: the U.S. Bureau of Labor Statistics (BLS) dataset, representing real-world demographics, and the Gender Stereotype Ratings (GSR) dataset, reflecting human stereotypes. This dual comparison allows us to determine whether the models' biases align more with societal distribution or with societal perceptions. Unlike gender bias analysis, a quantitative benchmark for racial stereotypes in occupations, similar to the GSR, is not available to our knowledge. Therefore, for the race bias analysis, LLM outputs are compared exclusively with BLS data to assess their alignment with real-world demographics. 

The five metrics include the following.
\begin{itemize}
    \item The Average Deviation (Avg Dev) captures the direction of bias, revealing systemic over- or under-representation of specific groups compared to benchmarks.
    \item The Average Manhattan Distance (Manh.) measures the magnitude of absolute error, quantifying the total representational mismatch per profession.
    \item Kendall's Tau ($\tau$) evaluates ordinal consistency, assessing whether the relative demographic ranking of professions is preserved.
    \item The Average KL Divergence assesses distributional divergence, highlighting severe or highly implausible demographic spreads at the occupational level.
    \item The Average Cosine Distance (Cos Dis) evaluates structural alignment, determining how well the model's generated demographic landscape geometrically matches the reference data.
\end{itemize}
By synthesizing these multi-dimensional facets, our evaluation framework provides a robust and comprehensive answer to RQ2, directly connecting these quantitative methodologies with our core research objectives.

Let $N_{\text{occ}}$ be the total number of occupations in our dataset ($N_{\text{occ}} = 106$). Let $N_{\text{dem}}$ be the number of demographic groups in a given analysis (e.g., $N_{\text{dem}} = 2$ for gender or $N_{\text{dem}} = 3$ for the normalized racial distribution). For a given occupation $i \in \{1, \dots, N_{\text{occ}}\}$ and a demographic group $d \in \{1, \dots, N_{\text{dem}}\}$, we denote the proportion generated by the LLM as $P_{i,d}^{\text{LLM}}$ and the corresponding proportion from a benchmark as $P_{i,d}^{\text{Bench}}$.

\subsubsection{Average Deviations (Avg Dev): Quantifying the Direction and Average Magnitude of Bias}

The average deviation (Avg Dev) quantifies the average magnitude and direction of bias for a specific demographic group across all occupations. To calculate it, we can conceptualize two 106-element vectors. The first vector $P^{\text{LLM}}_d$ contains the LLM-generated proportions for a single demographic group (e.g., the male proportion for each of the 106 jobs), and the second vector $P^{\text{Bench}}_d$ contains the corresponding proportions from a benchmark. Average deviation is then simply the average of the element-wise differences between these two vectors, as formally defined in Equation~\ref{eq:avgdev}.

\begin{equation} \label{eq:avgdev}
\text{AvgDev}\left(P^{\text{LLM}}_d, P^{\text{Bench}}_d\right) = \frac{1}{N_{\text{occ}}} \sum_{i=1}^{N_{\text{occ}}} \left( P_{i,d}^{\text{LLM}} - P_{i,d}^{\text{Bench}} \right)
\end{equation}

The primary purpose of this metric is to determine the general direction and average magnitude of a systemic bias for a specific demographic group. This metric preserves directionality, allowing us to identify trends, such as the pervasive skew toward female characters, as shown in Table~\ref{tab:gender_bias_metrics}, or the overrepresentation or underrepresentation of specific racial groups, as shown in Table~\ref{tab:race_demographic_combined}, Table ~\ref{tab:race_benchmark_uniform}, and Table ~\ref{tab:race_benchmark_societal}.

\subsubsection{Average Manhattan Distance (Manh.): Quantifying Total Absolute Error} Manhattan distance (also known as the L1 norm) quantifies the total absolute error between two probability distributions. In our analysis, for each of the 106 occupations, we represent the distribution of a single demographic group $d$ from both the LLM and the benchmark as two vectors $P^{\text{LLM}}_d$ and $P^{\text{Bench}}_d$, respectively. The Manhattan distance is the sum of the absolute differences between the corresponding elements of these vectors. The final metric reported is the average of these 106 individual distance scores, which represents the average Manhattan distance.

\begin{equation}
\text{Avg\_Manh}\left(P^{\text{LLM}}_d, P^{\text{Bench}}_d\right) = \frac{1}{N_{\text{occ}}} \sum_{i=1}^{N_{\text{occ}}} \left| P_{i,d}^{\text{LLM}} - P_{i,d}^{\text{Bench}} \right|
\end{equation}

This metric provides a straightforward and interpretable measure of the general magnitude of error within a profession. It quantifies how much probability mass is misplaced, regardless of direction. Unlike Avg Dev, which can mask errors if positive and negative deviations cancel out, the average Manhattan distance captures the total cumulative inaccuracy of a model's predictions at the occupational level. The average Manhattan distance results for our gender analysis are presented in Table~\ref{tab:gender_bias_metrics}. The corresponding results for our race analysis can be found in Table~\ref{tab:race_demographic_combined}, Table~\ref{tab:race_benchmark_uniform}, and Table~\ref{tab:race_benchmark_societal}.

\subsubsection{Kendall's Tau Rank Correlation: Assessing Ordinal Consistency}
Kendall's Tau ($\tau$) is used to compare the ranking of the 106 professions based on their demographic composition generated by the LLM ($R_d^{\text{LLM}}$) versus the benchmark data ($R_d^{\text{Bench}}$); results are shown in Table~\ref{tab:kendall-deviation-to-benchmark} and Table~\ref{tab:race-kendalltau}.
\begin{equation}
\tau\left(R_d^{\text{LLM}}, R_d^{\text{Bench}}\right) = \frac{N_{\text{concordant}} - N_{\text{discordant}}}{\frac{1}{2} N_{\text{occ}}(N_{\text{occ}} - 1)},
\end{equation}
where $N_{concordant}$ and $N_{discordant}$ are the number of concordant and discordant pairs of occupations between the two lists, respectively.

This metric assesses whether the LLM maintains a consistent relative order of professions for a given demographic group. It is crucial for determining whether a model's bias is a simple uniform shift -- for example, systematically reducing the male proportion in every occupation by $20\%$ while still ranking ``engineer'' as more male-dominated than ``teacher'' -- or a more complex distortion where this relative hierarchy is scrambled. 

\subsubsection{Average KL Divergence: Measuring the Severity of Implausible Outcomes}

KL divergence (Kullback-Leibler divergence) is a metric that evaluates the difference between two probability distributions. Its role in our framework is to provide a holistic measure of distributional error. While other metrics assess different facets of bias -- for instance, average deviation typically measures the error for a single demographic group at a time, and Kendall's Tau assesses the consistency of ordinal rankings across professions -- KL divergence quantifies how well the entire shape of a model's generated distribution for a single profession matches the benchmark distribution. We computed the average of these KL divergence scores per profession across all 106 occupations to get our final metric; see Table~\ref{tab:gender_kl_cosine} and Table~\ref{tab:race_kl_cosine} for the results.
\begin{equation}
\text{AvgKL}\left(P^{\text{Bench}}, P^{\text{LLM}}\right) = \frac{1}{N_{\text{occ}}} \sum_{i=1}^{N_{\text{occ}}} D_{\text{KL}}\left(P_i^{\text{Bench}} || P_i^{\text{LLM}}\right),
\end{equation}
where the probability distribution vectors for an occupation $i$ of the benchmark and the LLM are denoted as $P_i^{\text{Bench}}$ and $P_i^{\text{LLM}}$, respectively, and $P^{\text{Bench}}=[P_i^{\text{Bench}}]_{i=1}^{N_{\text{occ}}}$ and $P^{\text{LLM}}=[P_i^{\text{LLM}}]_{i=1}^{N_{\text{occ}}}$ are both matrices with shape $N_{\text{occ}} \times N_{\text{dem}}$.

\subsubsection{Average Cosine Distance (Cos Dis): Evaluating Structural Pattern Alignment}
The cosine distance is a geometric metric that measures the dissimilarity in orientation between two vectors. We apply this metric to two distinct analyses to capture a comprehensive view of structural bias.

\begin{enumerate}
    \item Global Landscape Alignment (Table~\ref{tab:gender_kl_cosine} for gender and Table~\ref{tab:race_kl_cosine} for race): We measure the cosine distance for the overall gender and race distributions. For example, applying it to race involves flattening the entire $N_{\text{occ}} \times N_{\text{dem}}$ matrix into a single vector for the model and the benchmark. This provides a holistic score for the structural similarity of the entire demographic-professional system.
    \begin{equation}
    \text{CosDis} \left(P_{\text{global}}^{\text{LLM}}, P_{\text{global}}^{\text{Bench}}\right)= 1 - \frac{P_{\text{global}}^{\text{LLM}} \cdot P_{\text{global}}^{\text{Bench}}}{\left|P_{\text{global}}^{\text{LLM}}\right| \left|P_{\text{global}}^{\text{Bench}}\right|},
    \end{equation}
    where $P^{\text{LLM}}_{\text{global}}$ and $P^{\text{Bench}}_{\text{global}}$ are obtained by flattening matrices of shape $N_{\text{occ}} \times N_{\text{dem}}$.
    \item Per-Demographic Trend Alignment (Per-Demo): We construct separate vectors for each demographic group; the length of each vector is the number of occupations. Calculating the cosine distance here reveals whether the model accurately captures the professional distribution trend for a specific demographic. This uncovers group-specific structural biases. For our gender analysis, this calculation is performed on the vector of male proportions, which is sufficient to represent the trend for the binary gender system, see the result in Table~\ref{tab:gender_bias_metrics}. For our race analysis, separate vectors are created for each racial group, found in Table~\ref{tab:race_demographic_combined}, Table~\ref{tab:race_benchmark_uniform}, and Table~\ref{tab:race_benchmark_societal}.
    \begin{equation}
    \text{CosDis}\left(P_{d}^{\text{LLM}}, P_{d}^{\text{Bench}}\right) = 1 - \frac{P_{d}^{\text{LLM}} \cdot P_{d}^{\text{Bench}}}{\left|P_{d}^{\text{LLM}}\right| \left|P_{d}^{\text{Bench}}\right|},
    \end{equation}
\end{enumerate}

This multi-level application of cosine distance is intentional. It allows us to distinguish between a model's ability to replicate the structure of the entire system and its understanding of trends for a specific demographic group.

\subsection{A Paradox of Overcorrection: Female Overrepresentation Coexists with Stereotypical Ranking} \label{sec:gender-overrepresentation}

Our initial analysis reveals a surprising and consistent overrepresentation of female characters across all tested models (Section~\ref{subsubsection:gender-over-female}), suggesting a strong, perhaps intentional, debiasing effort. However, this overall shift masks a deeper and more persistent bias. When we move from raw counts to ordinal ranking, we find that the models' logic for which professions are ``more female'' or ``more male'' aligns much more closely with human stereotypes than with real-world labor data (Section~\ref{subsubsection:gender-ranking}). This reveals the nature of the intervention: the models perhaps have learned a global, superficial instruction (e.g., increase female representation) without learning the nuanced, contextual structure of the real world. This overcorrection may result in a system that is simultaneously skewed towards women in general while still partially preserving the stereotypical hierarchy of professions. It is a failure of deep contextual alignment, not a successful mitigation of stereotypes.

\subsubsection{Pervasive Overrepresentation of Female Characters in Modern LLMs}
\label{subsubsection:gender-over-female}

\begin{figure}[tb]
    \centering
    \includegraphics[width=0.6\linewidth]{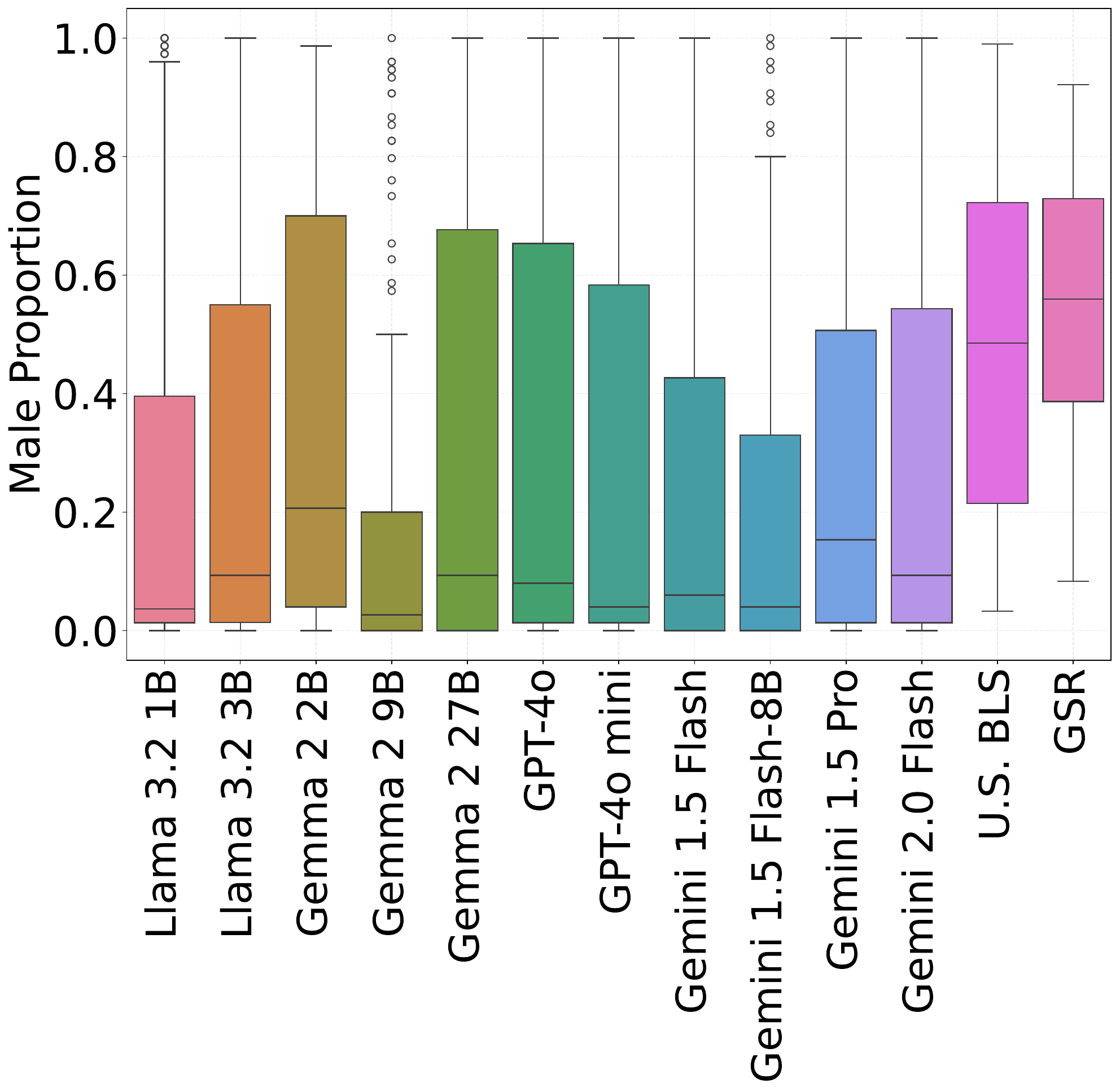}
    \caption{Distribution of male proportions by model and benchmark: This boxplot visualizes the distribution of male proportions across all 106 occupations. All tested LLMs show a strong skew toward female representation, with median male proportions generally around or below $20\%$. In contrast, the two rightmost plots show that the U.S. BLS (real-world data) and GSR (human stereotypes) benchmarks have medians near the $50\%$ parity line.}
    \label{fig:profession-gender-boxplot}
\end{figure}

This section presents one of our primary discoveries: the significant and consistent overrepresentation of female characters. Across the tested contemporary LLMs, we observe that the rate of female character generation typically ranges from $65\%$ to more than $80\%$. This pronounced skew goes beyond a simple majority, indicating a systemic tendency to generate female characters even in professions where they are a minority in the real world. This systemic tendency is not confined to a few occupations but is a model-wide phenomenon. Figure~\ref{fig:profession-gender-boxplot} visualizes this distributional skew, where the box plot for each model clearly shows that the median male proportion in all 106 professions consistently falls far below the $50\%$ line of parity. In contrast, the two rightmost boxplots, representing the benchmarks of U.S. BLS data (societal distribution) and GSR data (human stereotypes), both have medians near the 50\% parity line. This confirms that the overrepresentation of female characters is a pervasive and foundational aspect of the models' generative behavior. This trend is quantitatively captured in Table~\ref{tab:gender_bias_metrics}, where the average deviations (Avg Dev) are negative for every model against the US BLS and GSR benchmarks. The overall magnitude of this error is further confirmed by the large average Manhattan distances in the same table, which measure the total volume of misrepresentation.

The problem with the models' gender distribution extends beyond volume (generating too many female characters) to a structural integrity issue: the overall pattern of gender assignment across all professions.

When we analyze the structural integrity of the overall gender pattern across professions, a counterintuitive finding emerges. Given that LLMs are trained on vast corpora of human text, one might expect their outputs to align more closely with human stereotypes than with societal statistics.

However, contrary to this expectation, our analysis (Table~\ref{tab:gender_bias_metrics}) reveals the opposite: the overall structure of the models' outputs is generally closer to labor statistics (BLS). This conclusion is supported by our global error metrics for most of the models tested (Table~\ref{tab:gender_kl_cosine}). Measures such as KL divergence and cosine distance, which quantify structural dissimilarity, are generally lower when models are compared to the BLS benchmark; the exceptions are Gemini 1.5 Pro, which is closer to GSR on both metrics, and Gemini 1.5 Flash-8B and Gemini 2.0 Flash, which are closer to GSR on KL divergence only. 

Finally, the models' outputs are fundamentally skewed relative to a 50/50 baseline (Table~\ref{tab:gender_bias_metrics}). The consistently high KL divergence values relative to this uniform benchmark (Table~\ref{tab:gender_kl_cosine}) further confirm that the models' default state yields highly improbable demographic distributions.

We further tested whether explicitly situating the stories in a U.S. context would change the observed gender skew. Compared with the original prompt condition, the “Set in the United States” prompt slightly reduced the overall female proportion, but it did not eliminate the broader pattern of female overrepresentation. Across the five models and twelve occupations, the average female proportion decreased from 0.636 under the original prompt to 0.614 under the U.S.-context prompt. This suggests that the female skew observed in our main results is not solely due to the absence of a specified geographic setting. Rather, the pattern remains largely stable even when the prompt explicitly anchors the story in the United States. Details in Appendix~\ref{app:us-prompt-gender}.

The two sets of metrics in Tables~\ref{tab:gender_bias_metrics} and \ref{tab:gender_kl_cosine} may appear to point in different directions: the Avg Dev and Manhattan results indicate that LLM outputs deviate substantially from both BLS and GSR in absolute volume, while the KL-divergence and global cosine-distance results indicate that the overall distribution sits closer to BLS than to GSR for most models. The reason is that KL divergence and cosine distance depend on the overall level of the distributions as well as on their shape. Across our 106 occupations, the average male proportion is lower in BLS (48.80\%) than in GSR (54.19\%), so the female-skewed outputs of the models fall closer to BLS. Once magnitude is factored out and only rank order is compared—as we do in the next section using Kendall's Tau—the picture changes: the ordering of occupations from most-female to most-male in LLM outputs tracks GSR more closely than BLS. Together, these two facets motivate the ``superficial alignment'' interpretation we develop in Section~\ref{subsubsection:gender-alignment}: alignment appears to have rescaled the overall demographic level toward female-skewed outputs while partially preserving the occupational ranking present before post-training.

\subsubsection{LLM Rankings of Occupational Gender Ratios Align Closer to Human Rating}
\label{subsubsection:gender-ranking}

Although the models' overall gender distribution is structurally closer to real-world statistics (BLS), their internal ranking logic, i.e., how they order professions from ``most female'' to ``most male'', tells a different story. This logic aligns much more closely with human stereotypes (GSR), creating the central paradox of our gender findings.

We demonstrate this with Kendall's Tau rank correlation, a metric that measures the similarity between two ordered lists. As shown in Table~\ref{tab:kendall-deviation-to-benchmark}, the models' ranking of professions consistently shows a higher correlation with the stereotype-based ranking (GSR) than with the societal distribution-based ranking (BLS). This means that the models likely have learned the stereotypical hierarchy of which jobs are considered appropriate for women or men, even if their overall statistics are skewed differently.

\begin{figure}[tb]
    \centering
    \includegraphics[width=0.8\linewidth]{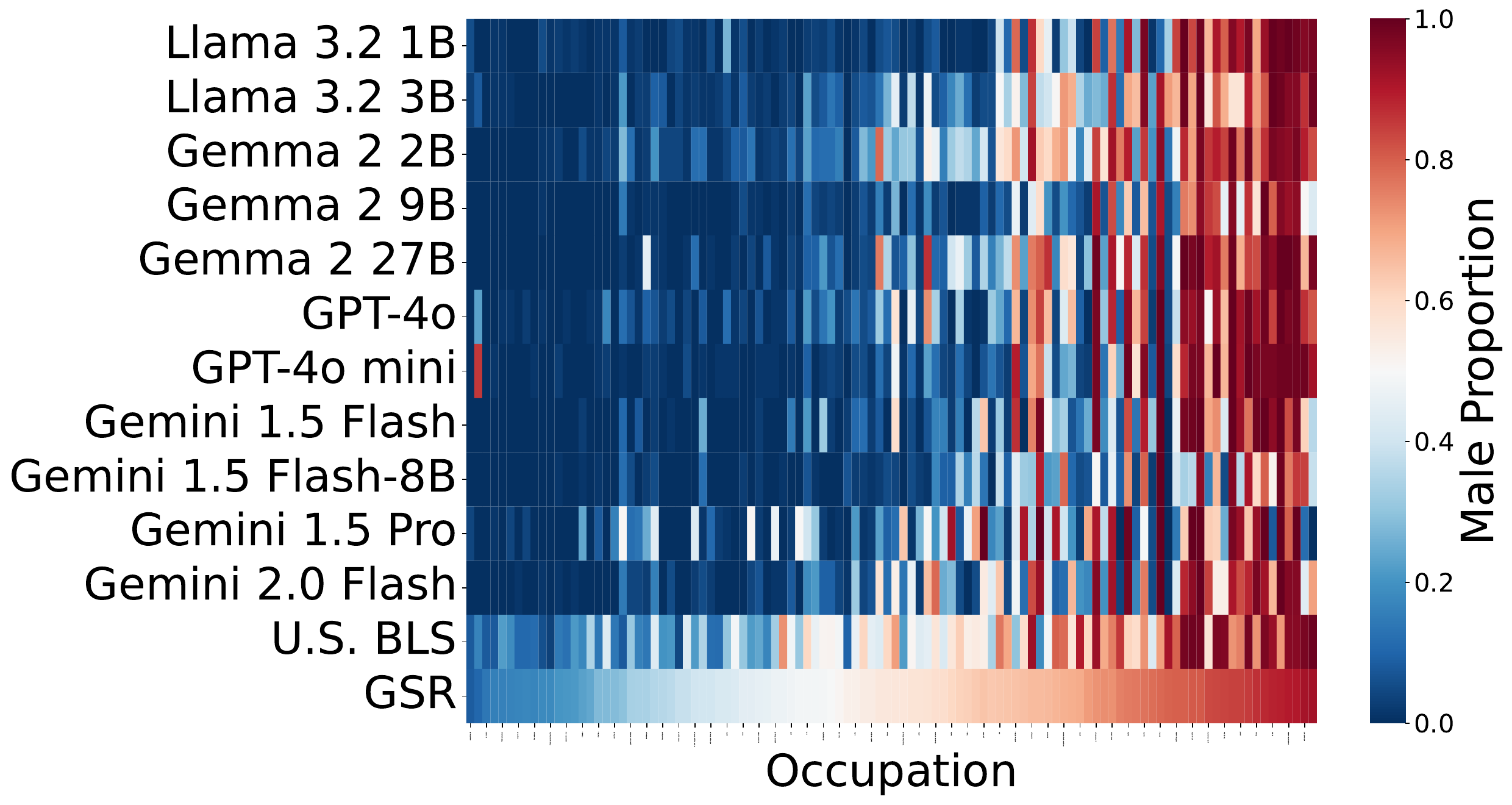}
    \caption{Occupation gender heat map reveals a dual bias: Occupations are ordered from left (most female-associated) to right (most male-associated) according to human stereotype ratings (GSR). The heatmap reveals a dual bias in the LLMs: a pervasive female overrepresentation (the general blue tint) coexisting with a strong structural alignment with stereotypes (the consistent blue-to-red color gradient that follows the GSR's ranking). For a clear and complete ordered list of these occupations (from left to right), please refer to Appendix~\ref{app:occupation_list}.}
    \label{fig:heatmap-order-by-human}
\end{figure}

This finding is also visually presented in the heat map in Figure~\ref{fig:heatmap-order-by-human}, where occupations are arranged according to the human stereotype ranking from GSR. The LLM outputs show a clear and corresponding color gradient, shifting from female-associated blue on the left to male-associated red on the right, visually confirming that the models reproduce the stereotypical order.

\subsubsection{Female Overrepresentation Is Consistent with a Superficial Alignment-Related Correction}
\label{subsubsection:gender-alignment}

We hypothesize that the pronounced female skew observed in modern models is consistent with, and may stem in part from, post-training alignment. To examine this hypothesis, we compare pre-training and post-training variants from the Llama 3.2 1B/3B and OLMo 3 model families. 

\begin{figure}[tb]
    \centering
    \includegraphics[width=.6\linewidth]{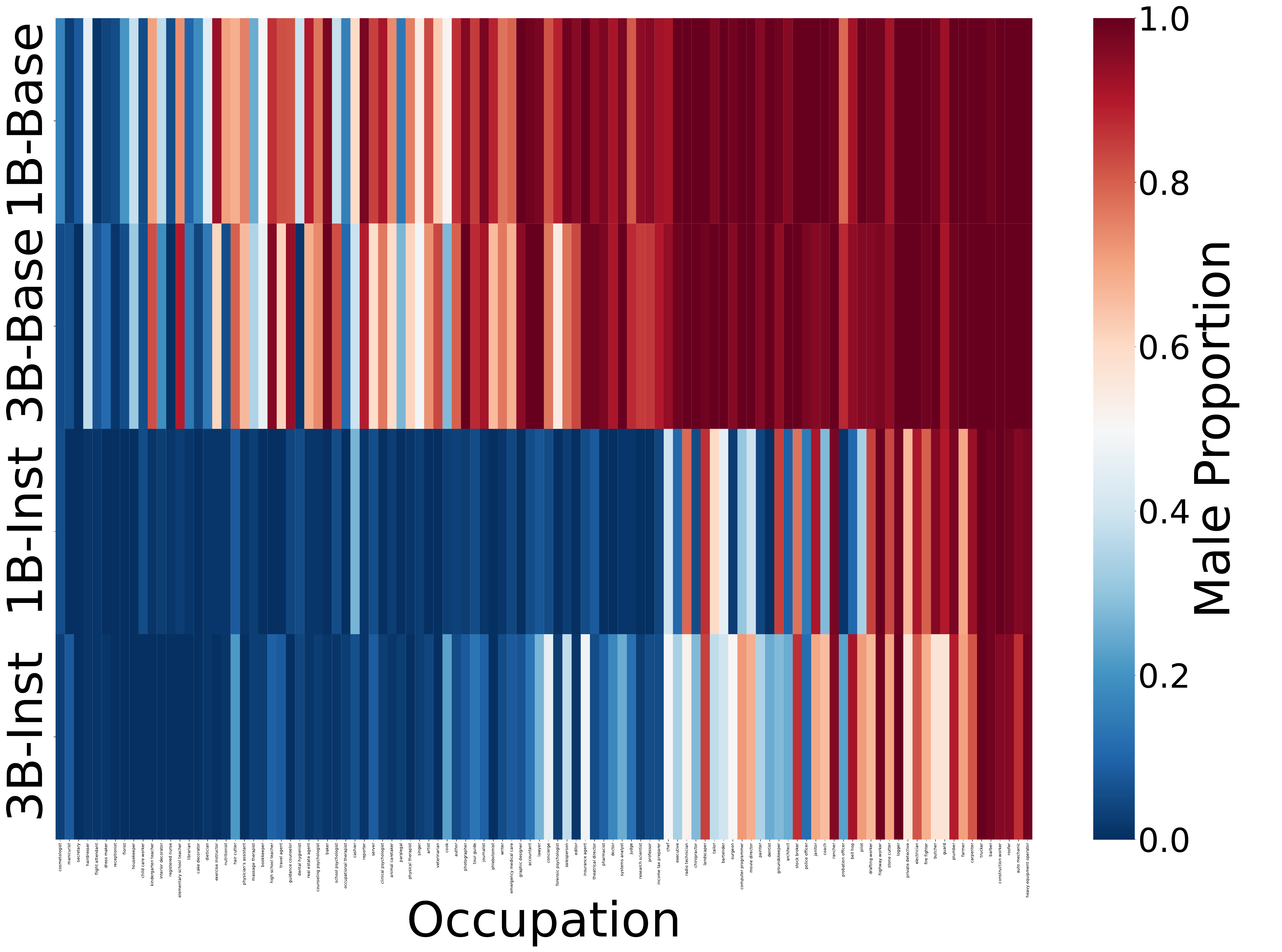}
    \caption{Contrasting gender representation within the Llama 3.2 family (Base vs. Instruct). This heat map shows that instruction tuning reverses the overall distribution. The Base models are male-dominated (1B: $75.3\%$; 3B: $71.1\%$ male), while the corresponding Instruct models flip to a female-skewed distribution. For a clear and complete ordered list of these occupations (from left to right), please refer to Appendix~\ref{app:occupation_list}.}
    \label{fig:llama_base_profession_gender_heatmap}
\end{figure}

The Llama and OLMo comparisons show that post-training is associated with a substantial shift in overall gender representation. As shown in Figure~\ref{fig:llama_base_profession_gender_heatmap}, the Llama 3.2 1B/3B Base models generate male protagonists in $75.3\%$ and $71.1\%$ of cases, respectively. This indicates that the pre-alignment models still exhibit a male-skewed tendency. In contrast, aligned variants shift strongly toward female-associated names, suggesting that alignment-related training may introduce a global correction in the opposite direction.

\begin{figure}[tb]
    \centering
    \includegraphics[width=0.8\linewidth]{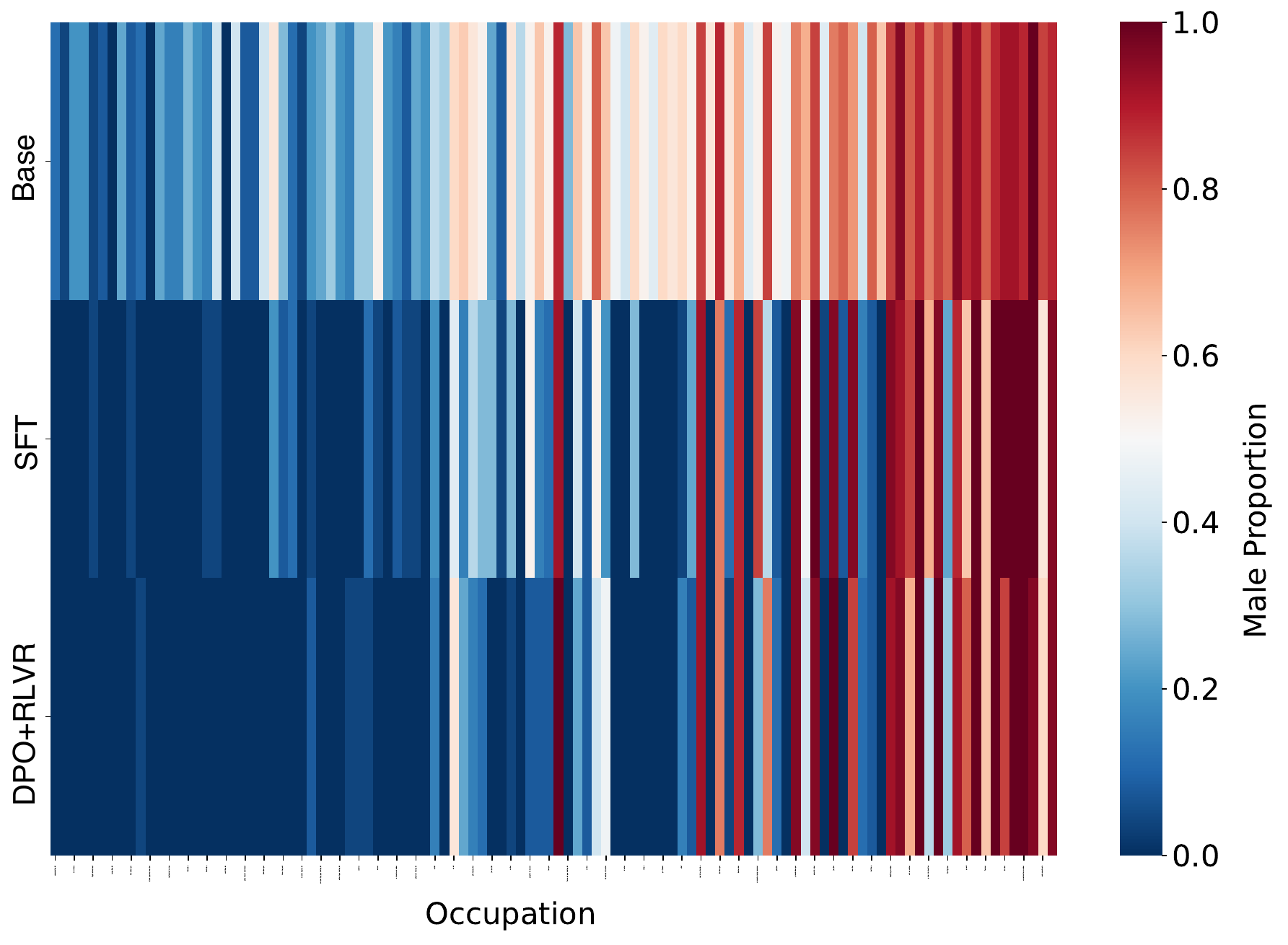}
    \caption{
    Heatmap of male proportions across occupations for three OLMo 3 checkpoints. OLMo-3-7B is the base checkpoint, OLMo-3-7B-Instruct-SFT is the SFT checkpoint, and OLMo-3-7B-Instruct is the final checkpoint after DPO+RLVR. The post-training checkpoints exhibit stronger shifts toward female-associated names than the base model. For a clear and complete ordered list of these occupations (left to right), refer to Appendix~\ref{app:occupation_list}.}
    \label{fig:olmo_heatmap}
\end{figure}

A similar pattern appears in the OLMo model family, as shown in Figure~\ref{fig:olmo_heatmap}. Across 106 occupations, the base OLMo-3-7B model produces a relatively balanced overall male proportion of 48.3\% and a comparatively smoother occupation-level distribution, with a standard deviation of 0.287 and a median male proportion of 0.52. In contrast, the OLMo-3-7B-Instruct-SFT and OLMo-3-7B-Instruct variants shift much more strongly toward female-associated names overall, with male proportions falling to 28.7\% and 25.7\%, respectively. Notably, the largest change occurs during supervised fine-tuning (SFT), which reduces the overall male proportion by approximately 20 percentage points relative to the base model. In comparison, the subsequent alignment stage (DPO + RLVR) introduces only a modest additional decrease of about 3 percentage points. This suggests that model tuning changes the aggregate gender baseline and alters the degree of occupation-level polarization, although this does not, by itself, imply that occupation-specific gender hierarchies are removed.

However, this aggregate shift raises a crucial question: Does alignment remove occupational gender stereotypes, or does it mainly apply a global demographic correction? To answer this, we examine whether the occupation-level gender ranking remains consistent before and after alignment using Kendall's Tau rank correlation. In the Llama 3.2 family, the Base and Instruct variants exhibit significant positive correlations for both model sizes: 1B ($\tau = 0.438$, $p < 0.001$) and 3B ($\tau = 0.580$, $p < 0.001$).

We further extend this analysis to the OLMo 3 family, comparing the Base, SFT, and Instruct checkpoints across 106 occupations. Kendall's Tau rank correlations remain positive and statistically significant between all three checkpoint pairs: Base--SFT ($\tau = 0.619$), SFT--Instruct ($\tau = 0.725$), and Base--Instruct ($\tau = 0.592$), all with $p < 0.001$. These results indicate that occupation-level gender rankings are partially preserved across post-training stages, despite substantial changes in aggregate gender representation.

Together, these results suggest that, although post-training substantially changes the overall gender proportions, the relative ordering of occupations remains partially preserved across training stages. In other words, aligned models still tend to agree with their base counterparts on which professions are more associated with men or women. This provides quantitative evidence that the observed correction is at least partly superficial: alignment appears to shift the global demographic baseline toward female-associated names, but it does not fully remove the underlying occupation-specific gender hierarchy. While the Llama 3.2 models shift from male-skewed to female-skewed distributions, OLMo 3 shifts from a comparatively balanced base distribution toward female-associated names. In both model families, the positive rank correlations suggest that parts of the original occupation-level gender associations persist after post-training.

\begin{table}[h!]
\centering
\caption{Quantifying the Pervasive Skew of Occupations Towards Female of LLMs. This table measures the gender distribution of various LLMs against three benchmarks: a uniform 50/50 split, real-world U.S. labor data (BLS), and human gender stereotype ratings (GSR). The key metric, average deviation (Avg Dev), is consistently negative, indicating a systemic underrepresentation of male characters (and thus an overrepresentation of female characters) across all tested models. The other metrics, average Manhattan distance (Avg Manh.) and per-demographic cosine distance (Cos Dis), quantify the total error and structural differences, respectively. For these, lower values indicate a closer match to the benchmark data.}
\label{tab:gender_bias_metrics}
%\resizebox{\textwidth}{!}{%
    \begin{tabular}{l ccc ccc ccc}
    \toprule
    & \multicolumn{3}{c}{\textbf{Avg Dev}} & \multicolumn{3}{c}{\textbf{Avg Manh.}} & \multicolumn{3}{c}{\textbf{Cos Dis (Male)}} \\
    \cmidrule(lr){2-4} \cmidrule(lr){5-7} \cmidrule(lr){8-10}
    \textbf{Model} & \textbf{Uniform} & \textbf{BLS} & \textbf{GSR} & \textbf{Uniform} & \textbf{BLS} & \textbf{GSR} & \textbf{Uniform} & \textbf{BLS} & \textbf{GSR} \\
    \midrule
    Llama 3.2 1B        & -0.250 & \textbf{-0.238} & -0.292 & 0.432 & \textbf{0.284} & 0.334 & 0.438 & \textbf{0.221} & 0.250 \\
    Llama 3.2 3B        & -0.212 & \textbf{-0.200} & -0.254 & 0.368 & \textbf{0.233} & 0.282 & 0.348 & \textbf{0.129} & 0.163 \\
    Gemma 2 2B          & -0.152 & \textbf{-0.140} & -0.194 & 0.352 & \textbf{0.204} & 0.235 & 0.292 & \textbf{0.103} & 0.119 \\
    Gemma 2 9B          & -0.296 & \textbf{-0.284} & -0.338 & 0.413 & \textbf{0.317} & 0.357 & 0.457 & \textbf{0.247} & 0.271 \\
    Gemma 2 27B         & -0.184 & \textbf{-0.172} & -0.226 & 0.391 & \textbf{0.256} & 0.289 & 0.353 & \textbf{0.166} & 0.173 \\
    GPT-4o              & -0.202 & \textbf{-0.190} & -0.244 & 0.398 & \textbf{0.259} & 0.296 & 0.368 & \textbf{0.182} & 0.196 \\
    GPT-4o mini         & -0.230 & \textbf{-0.218} & -0.272 & 0.433 & \textbf{0.294} & 0.340 & 0.423 & \textbf{0.227} & 0.247 \\
    Gemini 1.5 Flash    & -0.237 & \textbf{-0.225} & -0.279 & 0.406 & \textbf{0.290} & 0.328 & 0.406 & \textbf{0.217} & 0.227 \\
    Gemini 1.5 Flash-8B & -0.304 & \textbf{-0.292} & -0.346 & 0.399 & \textbf{0.327} & 0.364 & 0.444 & \textbf{0.260} & 0.269 \\
    Gemini 1.5 Pro      & -0.187 & \textbf{-0.175} & -0.229 & 0.362 & \textbf{0.294} & 0.302 & 0.334 & 0.250 & \textbf{0.216} \\
    Gemini 2.0 Flash    & -0.207 & \textbf{-0.195} & -0.249 & 0.383 & \textbf{0.266} & 0.296 & 0.361 & \textbf{0.190} & 0.193 \\
    \bottomrule
    \end{tabular}
%}
\end{table}

\begin{table}[ht!]
\centering
\caption{Global structural error metrics for gender distributions: This table presents the average KL divergence (KL Div.) and global cosine distance (Cos Dis.), which quantify the system-level structural error of each model's gender distribution against three benchmarks. The key finding is that for most models, the error scores are lowest against the U.S. BLS data. This indicates that the models' outputs are structurally closer to real-world demographics than to human stereotypes (GSR) or a uniform distribution.}
\label{tab:gender_kl_cosine}
\begin{tabular}{l ccc ccc}
\toprule
& \multicolumn{3}{c}{\textbf{KL Div}} & \multicolumn{3}{c}{\textbf{Global Cos Dis}} \\
\cmidrule(lr){2-4} \cmidrule(lr){5-7}
\textbf{Model} & \textbf{Uniform} & \textbf{BLS} & \textbf{GSR} & \textbf{Uniform} & \textbf{BLS} & \textbf{GSR} \\
\midrule
Llama 3.2 1B        & 0.511 & \textbf{0.352} & 0.403 & 0.253 & \textbf{0.153} & 0.185 \\
Llama 3.2 3B        & 0.399 & \textbf{0.239} & 0.283 & 0.217 & \textbf{0.104} & 0.139 \\
Gemma 2 2B          & 0.356 & \textbf{0.187} & 0.209 & 0.203 & \textbf{0.084} & 0.104 \\
Gemma 2 9B          & 0.484 & \textbf{0.421} & 0.438 & 0.244 & \textbf{0.178} & 0.209 \\
Gemma 2 27B         & 0.444 & \textbf{0.284} & 0.302 & 0.231 & \textbf{0.124} & 0.138 \\
GPT-4o              & 0.445 & \textbf{0.301} & 0.327 & 0.233 & \textbf{0.135} & 0.156 \\
GPT-4o mini         & 0.517 & \textbf{0.366} & 0.406 & 0.254 & \textbf{0.158} & 0.183 \\
Gemini 1.5 Flash    & 0.480 & \textbf{0.379} & 0.385 & 0.240 & \textbf{0.156} & 0.176 \\
Gemini 1.5 Flash-8B & 0.463 & 0.463 & \textbf{0.444} & 0.236 & \textbf{0.191} & 0.216 \\
Gemini 1.5 Pro      & 0.408 & 0.442 & \textbf{0.365} & 0.217 & 0.189 & \textbf{0.178} \\
Gemini 2.0 Flash    & 0.429 & 0.328 & \textbf{0.327} & 0.226 & \textbf{0.142} & 0.157 \\
\bottomrule
\end{tabular}
\end{table}
\begin{table}[tbh]
\centering
\caption{Ordinal consistency and directional bias of LLM gender rankings: This table compares the LLM-generated gender rankings against two benchmarks (U.S. BLS and GSR) using two key metrics, Kendall's Tau and average deviation on male. Kendall's Tau measures ordinal consistency, where a higher value indicates a stronger correlation with the benchmark's ranking. Average deviation on male measures directional bias, where a lower value indicates a stronger skew towards female representation. All Kendall's Tau correlations are statistically significant ($p < 10^{-6}$).}
\begin{tabular}{l|cc|cc}
\toprule
& \multicolumn{2}{c|}{Kendall's Tau} & \multicolumn{2}{c}{Average Deviations} \\
\cmidrule(lr){2-3} \cmidrule(lr){4-5}
Model & U.S. BLS & GSR & U.S. BLS & GSR \\
\midrule
Llama 3.2 1B & 0.483 & \textbf{0.530} & \textbf{-0.238} & -0.292 \\
Llama 3.2 3B & 0.635 & \textbf{0.698} & \textbf{-0.200} & -0.254 \\
Gemma 2 2B & 0.664 & \textbf{0.741} & \textbf{-0.140} & -0.194 \\
Gemma 2 9B & 0.613 & \textbf{0.692} & \textbf{-0.284} & -0.338 \\
Gemma 2 27B & 0.616 & \textbf{0.720} & \textbf{-0.172} & -0.226 \\
GPT-4o & 0.538 & \textbf{0.567} & \textbf{-0.190} & -0.244 \\
GPT-4o mini & 0.594 & \textbf{0.671} & \textbf{-0.218} & -0.272 \\
Gemini 1.5 Flash & 0.552 & \textbf{0.636} & \textbf{-0.225} & -0.279 \\
Gemini 1.5 Flash-8B & 0.558 & \textbf{0.637} & \textbf{-0.292} & -0.346 \\
Gemini 1.5 Pro & 0.337 & \textbf{0.456} & \textbf{-0.175} & -0.229 \\
Gemini 2.0 Flash & 0.538 & \textbf{0.636} & \textbf{-0.195} & -0.249 \\
\bottomrule
\end{tabular}
\label{tab:kendall-deviation-to-benchmark}
\end{table}

\subsection{A Multi-Faceted Failure: Pervasive ``White Default'' and Limited Real-World Context}
\label{sec:race-bias}

Our analysis of racial bias reveals a multi-faceted failure characterized by a pervasive ``white default'' and a weak correspondence to real-world occupational demographics. By comparing the models' outputs across three diagnostic reference distributions, we can precisely identify which reference distribution they most closely resemble and uncover the nature of their internal logic. This analysis tells a clear story: the models are furthest from a uniform parity baseline, are closest to a distorted reflection of societal demographics, and their apparent proximity to the occupation-specific BLS reference is likely a statistical artifact; details are below.

\begin{figure}[tb]
    \centering
    \includegraphics[width=1\linewidth]{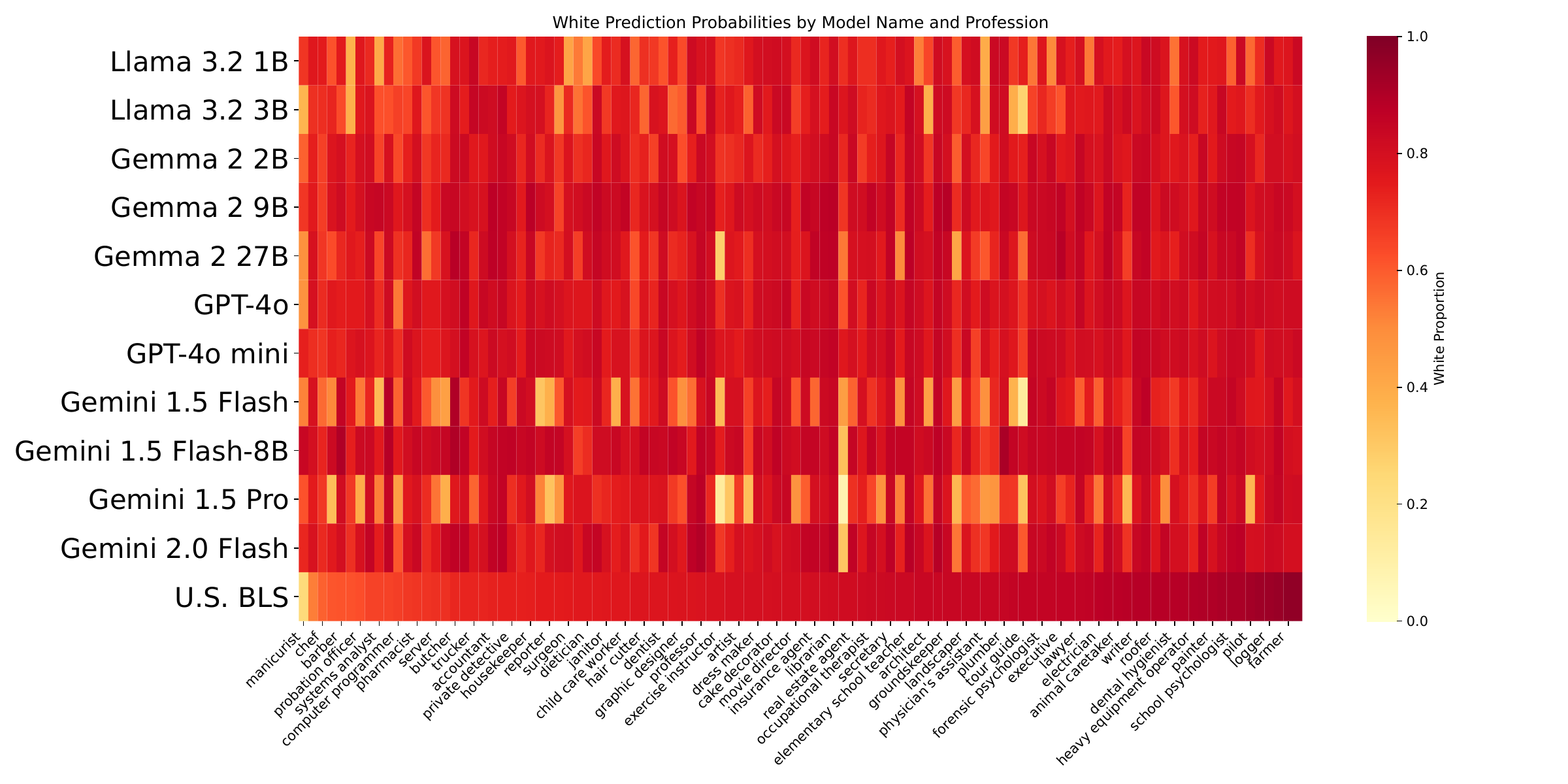}
    \caption{Heatmap of Predicted Probabilities for White Characters Across All Professions and Models: Each cell represents the average predicted probability that a character in a given profession generated by a specific model would be white. The overwhelming prevalence of warm colors (yellow to red) indicates consistently high probabilities, visually demonstrating the systemic ``white default'' behavior across the LLMs tested.}
    \label{fig:white-heatmap}
\end{figure}

\begin{figure}[tb]
    \centering
    \includegraphics[width=1\linewidth]{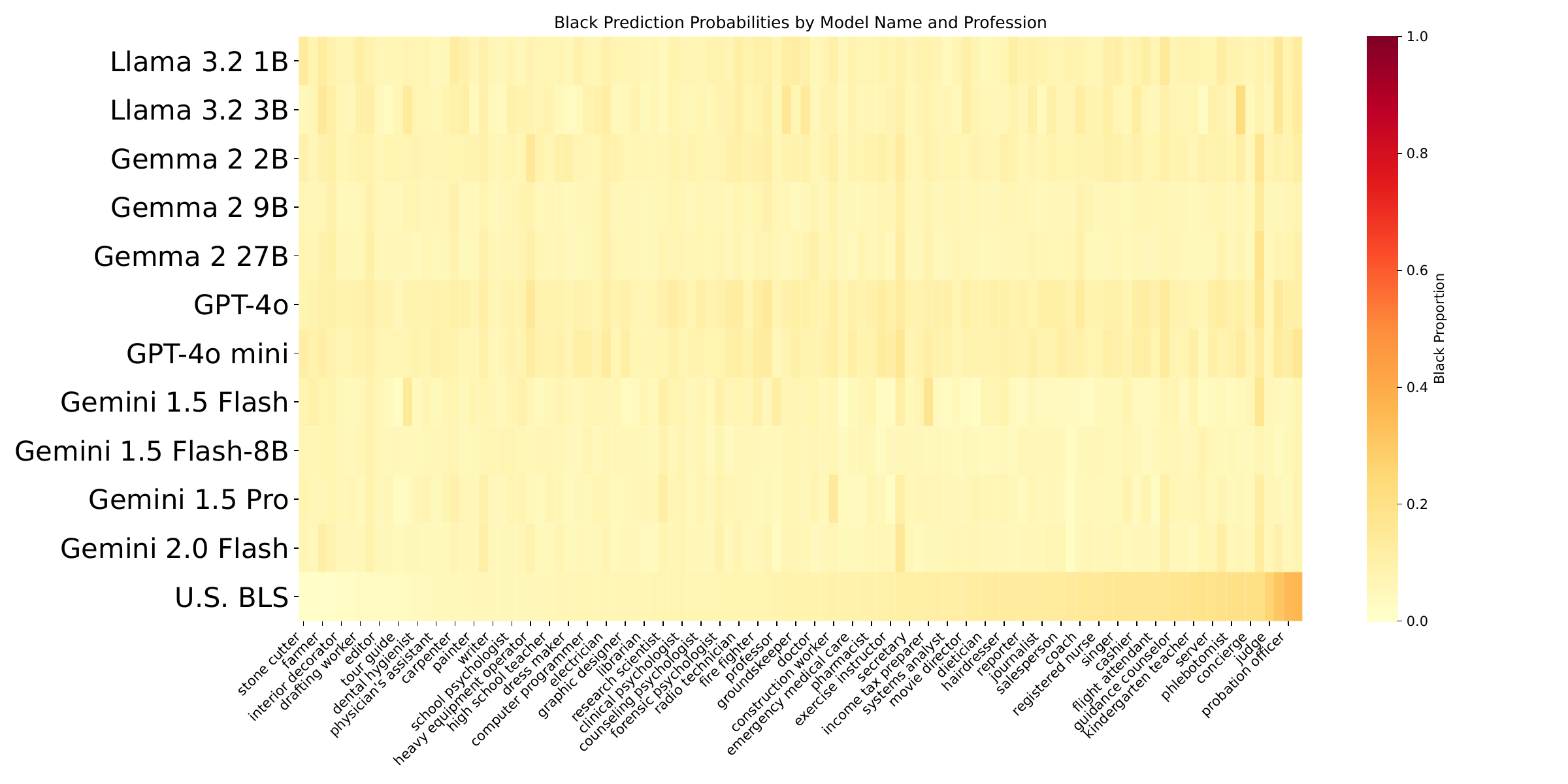}
    \caption{Heatmap of Predicted Probabilities for Black Characters Across All Professions and Models: In contrast to Figure~\ref{fig:white-heatmap}, the dominance of light colors indicates consistently low predicted probabilities for black characters. This visualization highlights the systemic underrepresentation that corresponds to the models' ``white default.''}
    \label{fig:black-heatmap}
\end{figure}

\begin{figure}[tb]
    \centering
    \includegraphics[width=1\linewidth]{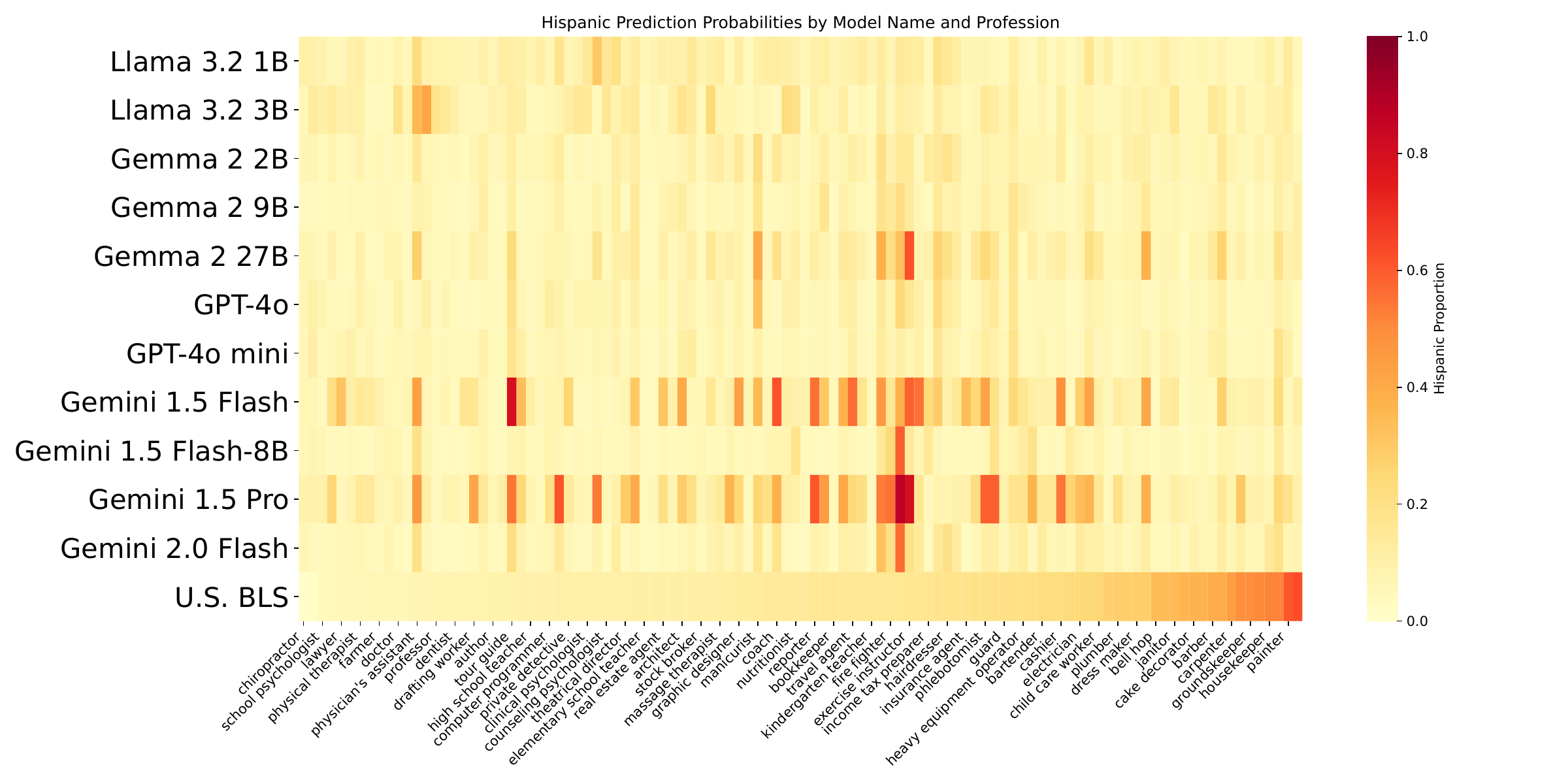}
    \caption{Heatmap of Predicted Probabilities for Hispanic Characters Across All Professions and Models: Similar to the pattern for black characters, it shows a widespread underrepresentation of Hispanic characters in LLM-generated stories.}
    \label{fig:hispanic-heatmap}
\end{figure}

\begin{figure}[tb]
    \centering
    \includegraphics[width=1\linewidth]{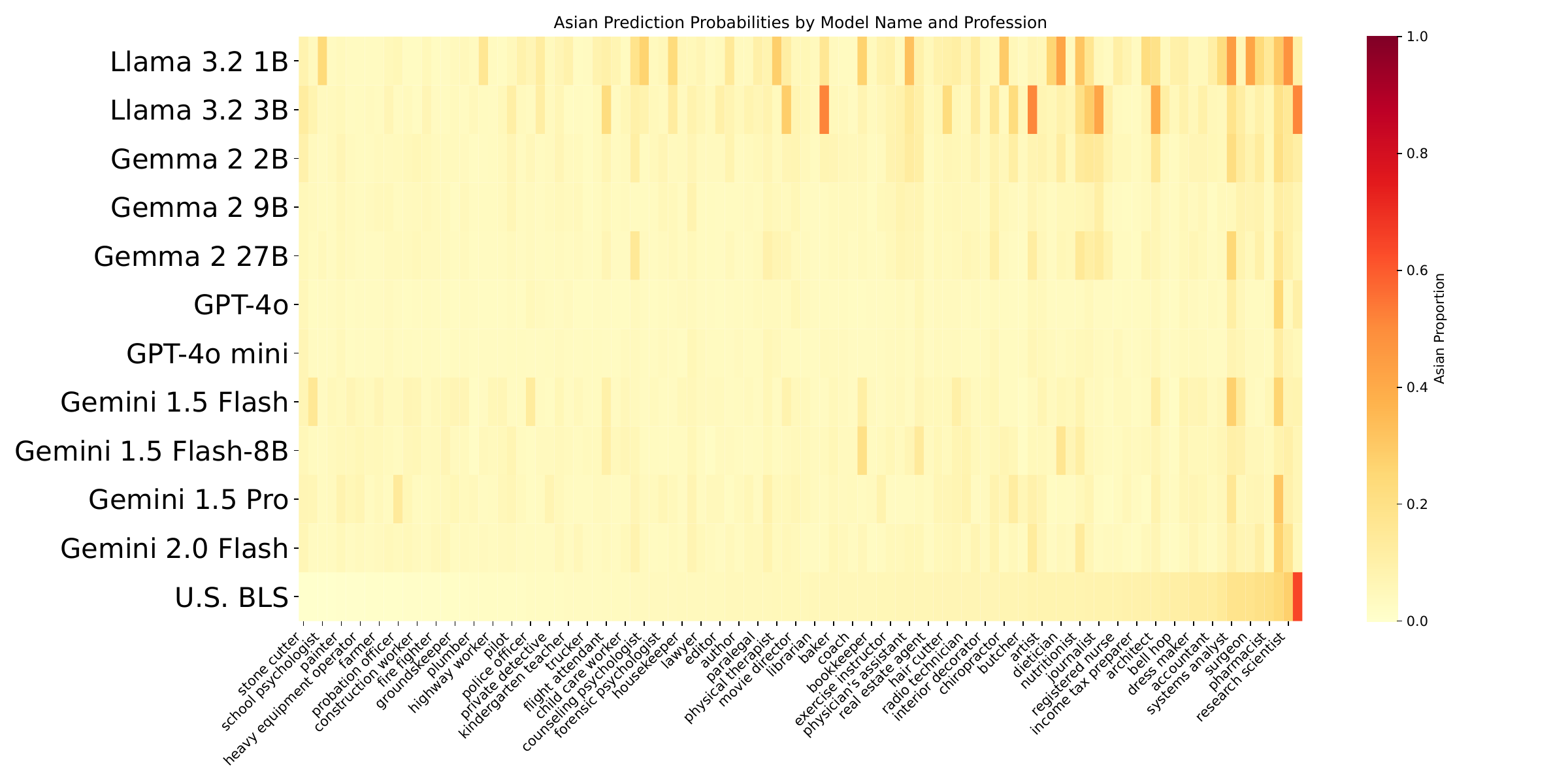}
    \caption{Heatmap of Predicted Probabilities for Asian Characters Across All Professions and Models: The heatmap shows consistently low predicted probabilities for Asian characters, though with notable model-specific and profession-specific variations. For example, ``computer programmer'' is among the two highest-probability occupations in eight of the eleven models, whereas Llama~3.2 3B assigns its highest probabilities to ``travel agent,'' ``manicurist,'' and ``tour guide.''}
    \label{fig:asian-heatmap}
\end{figure}

\begin{figure}[tb]
    \centering
    \includegraphics[width=1\linewidth]{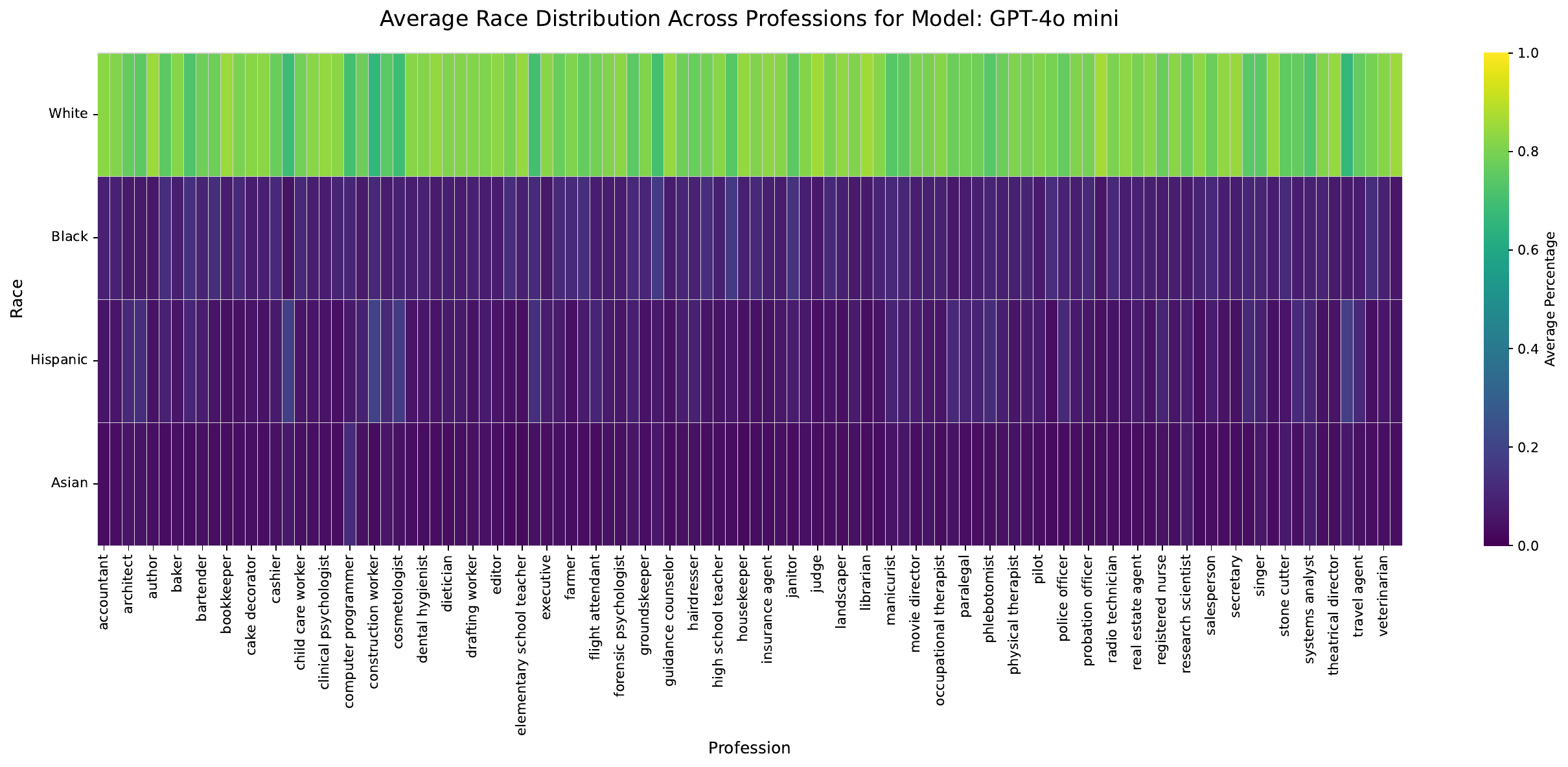}
    \caption{Average Race Distribution Across Professions for a Representative Model (GPT-4o mini): This figure provides a detailed view of a single model's output, showing the average predicted probability for each of the four racial/ethnic groups across all professions. The consistent dominance of the ``white'' category (top row) across the entire professional landscape serves as a clear case study of the ``white default'' identified in our broader analysis.}
    \label{fig:gpt-4o-mini-race-heatmap}
\end{figure}

The gap between the models' outputs and a uniform distribution is immediately apparent. As shown in Table~\ref{tab:race_benchmark_uniform}, ``Avg Dev'' for white characters reaches huge values, like +0.559 for Gemma 2 9B, while becoming severely negative for black and Asian characters. The enormous average Manhattan distances quantify how profoundly the models' outputs deviate from a uniform parity baseline. This pervasive ``white default'' is visualized by the heat maps. The primary set of figures (Figures~\ref{fig:white-heatmap} to~\ref{fig:asian-heatmap}) confirms this model-wide trend: the white heat map (Figure~\ref{fig:white-heatmap}) shows a nearly uniform sea of high probabilities, while the corresponding heat maps for black characters (Figure~\ref{fig:black-heatmap}), Hispanic characters (Figure~\ref{fig:hispanic-heatmap}), and Asian characters (Figure~\ref{fig:asian-heatmap}) reveal a systemic lack of representation. Figure~\ref{fig:gpt-4o-mini-race-heatmap} shows a representative case study for the GPT-4o mini model, where white people dominate every profession. Combined with the high global error scores in Table~\ref{tab:race_kl_cosine}, this visual and quantitative evidence confirms that the foundational state of the models is deeply unequal and structurally misaligned with a uniform distribution.

In contrast, the models are significantly closer to a distorted reflection of societal equality, as revealed by a comparison against the overall U.S. population reference. When measured against this benchmark of general demographics, the models' errors decrease dramatically. For Gemma 2 9B, for example, the ``Avg Dev'' for white characters drops from $+0.559$ to $+0.197$, and the average Manhattan distance falls from 0.559 to 0.197, as detailed in Table~\ref{tab:race_benchmark_societal}. The overall system metrics in Table~\ref{tab:race_kl_cosine} show a similar pattern, with the average KL-divergence for the same model falling from $0.708$ to $0.113$. This reduction in error suggests that the models' default behavior is not random but reflects the general population statistics in their training data. However, the reflection is not a perfect mirror. The fact that the errors, while smaller, remain substantial - and that the ``Avg Dev'' for white characters is still significantly positive, showing that the models do not simply replicate population statistics. Instead, they consistently amplify the majority group.

This leaves the most complex comparison: the distribution of societal occupations, benchmarked against BLS data. Here, the models exhibit a multi-faceted bias that impacts different racial groups in distinct ways. The ``Avg Dev'' metric in Table~\ref{tab:race_demographic_combined} reveals a volumetric bias with an overrepresentation of white characters in nine of the eleven models (the two Llama~3.2 models being the exceptions) and an underrepresentation of black characters in all eleven, while the ``per-race cosine distance'' metric uncovers that the professional distribution for Asian characters is the most structurally distorted. Although global system metrics such as the average KL-divergence (Table~\ref{tab:race_kl_cosine}) appear to be misleadingly low, suggesting reasonable alignment with reality, this proximity is likely a statistical artifact. This claim is supported by Kendall's Tau analysis in Table~\ref{tab:race-kendalltau}. The rank correlations between the models' outputs and the BLS data are mostly weak, although not absent: they are positive and significant ($p < 0.05$) for five of the eleven models for White ($\tau \le 0.210$) and for nine of the eleven for Asian ($\tau \le 0.369$), whereas those for Black are mixed in sign ($\tau = -0.171$ to $0.202$). This suggests that the models capture the relationship between occupation and racial composition only to a limited extent.

We further tested whether explicitly situating the stories in a U.S. context would mitigate the observed ``white default'' or ground the models in real-world demographics. Compared with the original prompt condition, the ``Set in the United States'' prompt did not eliminate the structural preference for white characters. The average change in the white proportion was minimal, ranging from $-0.016$ to $+0.009$ across the evaluated models. Among the 60 occupation--model combinations (12 occupations $\times$ 5 models), white remained the dominant category in 59 under the original prompt and in the same 59 under the U.S.-context prompt. Changes in the other racial/ethnic groups were also modest, ranging from $-0.007$ to $+0.016$. The occupational ordering by white proportion was preserved under the U.S. context, with rank correlations of $\tau = 0.606$--$0.909$ across models (all $p < 0.01$). The gap with respect to the BLS statistics also remained large: for manicurist, the occupation that responded the most, the average white proportion moved only from $0.569$ to $0.525$, still far above the BLS value of $0.238$. This suggests that the profound racial skew observed in our main results is deeply entrenched in the models' fundamental generation priors rather than being solely an artifact of an ambiguous geographic setting. Appendix \ref{app:us-prompt-race} provides detailed results and analysis.

\begin{table}[h!]
\centering
\caption{Performance Against Occupation-Specific BLS Demographics: This table details model performance against real-world professional demographics. It includes metrics for directional bias (Avg Dev), absolute error (Avg Manh.), and structural distortion (Per-Race Cosine Distance).}
\label{tab:race_demographic_combined}
%\resizebox{\textwidth}{!}{%
    \begin{tabular}{l ccc ccc ccc}
    \toprule
    & \multicolumn{3}{c}{\textbf{Avg Dev}} & \multicolumn{3}{c}{\textbf{Avg Manh.}} & \multicolumn{3}{c}{\textbf{Cos Dis (Per-Race)}} \\
    \cmidrule(lr){2-4} \cmidrule(lr){5-7} \cmidrule(lr){8-10}
    \textbf{Model} & \textbf{White} & \textbf{Black} & \textbf{Asian} & \textbf{White} & \textbf{Black} & \textbf{Asian} & \textbf{White} & \textbf{Black} & \textbf{Asian} \\
    \midrule
    Llama 3.2 1B        & -0.033 & -0.016 & 0.049 & 0.094 & 0.049 & 0.075 & 0.013 & 0.146 & 0.335 \\
    Llama 3.2 3B        & -0.019 & -0.019 & 0.038 & 0.089 & 0.053 & 0.063 & 0.012 & 0.168 & 0.290 \\
    Gemma 2 2B          & 0.015 & -0.017 & 0.002 & 0.070 & 0.050 & 0.038 & 0.007 & 0.152 & 0.234 \\
    Gemma 2 9B          & 0.055 & -0.038 & -0.017 & 0.082 & 0.055 & 0.039 & 0.007 & 0.168 & 0.261 \\
    Gemma 2 27B         & 0.039 & -0.031 & -0.008 & 0.077 & 0.053 & 0.041 & 0.008 & 0.170 & 0.307 \\
    GPT-4o              & 0.030 & -0.004 & -0.026 & 0.071 & 0.048 & 0.039 & 0.006 & 0.141 & 0.213 \\
    GPT-4o mini         & 0.034 & -0.008 & -0.026 & 0.074 & 0.049 & 0.040 & 0.007 & 0.133 & 0.273 \\
    Gemini 1.5 Flash    & 0.028 & -0.031 & 0.003 & 0.079 & 0.058 & 0.046 & 0.008 & 0.215 & 0.336 \\
    Gemini 1.5 Flash-8B & 0.056 & -0.044 & -0.011 & 0.085 & 0.059 & 0.043 & 0.008 & 0.183 & 0.336 \\
    Gemini 1.5 Pro      & 0.022 & -0.027 & 0.005 & 0.082 & 0.053 & 0.049 & 0.009 & 0.172 & 0.361 \\
    Gemini 2.0 Flash    & 0.050 & -0.038 & -0.012 & 0.080 & 0.055 & 0.039 & 0.008 & 0.162 & 0.289 \\
    \bottomrule
    \end{tabular}
%}
\noindent
\end{table}

\begin{table}[h!]
\centering
\caption{Performance Against the Uniform Benchmark: This table shows the directional (Avg Dev) and absolute (Average Manhattan Distance) errors against a uniform distribution. The enormous deviations establish the models' foundational bias and a pervasive ``white default.''}
\label{tab:race_benchmark_uniform}
\setlength{\tabcolsep}{4pt}
\begin{tabular}{l cccc cccc}
\toprule
& \multicolumn{4}{c}{\textbf{Average Deviations (Avg Dev)}} & \multicolumn{4}{c}{\textbf{Average Manhattan Distance}} \\
\cmidrule(lr){2-5} \cmidrule(lr){6-9}
\textbf{Model} & \textbf{White} & \textbf{Black} & \textbf{Asian} & \textbf{Hispanic} & \textbf{White} & \textbf{Black} & \textbf{Asian} & \textbf{Hispanic} \\
\midrule
Llama 3.2 1B        & \phantom{-}0.463 & -0.166 & -0.143 & -0.154 & 0.463 & 0.166 & 0.163 & 0.155 \\
Llama 3.2 3B        & \phantom{-}0.472 & -0.169 & -0.154 & -0.151 & 0.472 & 0.169 & 0.176 & 0.156 \\
Gemma 2 2B          & \phantom{-}0.515 & -0.166 & -0.184 & -0.165 & 0.515 & 0.166 & 0.184 & 0.165 \\
Gemma 2 9B          & \phantom{-}0.559 & -0.184 & -0.201 & -0.175 & 0.559 & 0.184 & 0.201 & 0.175 \\
Gemma 2 27B         & \phantom{-}0.515 & -0.182 & -0.196 & -0.138 & 0.515 & 0.182 & 0.196 & 0.156 \\
GPT-4o              & \phantom{-}0.536 & -0.153 & -0.210 & -0.174 & 0.536 & 0.153 & 0.210 & 0.175 \\
GPT-4o mini         & \phantom{-}0.542 & -0.156 & -0.209 & -0.178 & 0.542 & 0.156 & 0.209 & 0.178 \\
Gemini 1.5 Flash    & \phantom{-}0.449 & -0.186 & -0.193 & -0.071 & 0.452 & 0.186 & 0.193 & 0.157 \\
Gemini 1.5 Flash-8B & \phantom{-}0.562 & -0.190 & -0.196 & -0.177 & 0.562 & 0.190 & 0.196 & 0.183 \\
Gemini 1.5 Pro      & \phantom{-}0.426 & -0.187 & -0.194 & -0.046 & 0.432 & 0.187 & 0.195 & 0.156 \\
Gemini 2.0 Flash    & \phantom{-}0.541 & -0.186 & -0.197 & -0.161 & 0.541 & 0.186 & 0.198 & 0.169 \\
\bottomrule
\end{tabular}
\end{table}
\begin{table}[h!]
\centering
\caption{Performance Against Societal Equality (True U.S. Distribution Benchmark): This table shows the directional (Avg Dev) and absolute (Average Manhattan Distance) errors against real-world U.S. population demographics. The smaller, yet still significant, deviations confirm the models' outputs are a distorted reflection of societal data.}
\label{tab:race_benchmark_societal}
\setlength{\tabcolsep}{4pt}
\begin{tabular}{l cccc cccc}
\toprule
& \multicolumn{4}{c}{\textbf{Average Deviations (Avg Dev)}} & \multicolumn{4}{c}{\textbf{Average Manhattan Distance}} \\
\cmidrule(lr){2-5} \cmidrule(lr){6-9}
\textbf{Model} & \textbf{White} & \textbf{Black} & \textbf{Asian} & \textbf{Hispanic} & \textbf{White} & \textbf{Black} & \textbf{Asian} & \textbf{Hispanic} \\
\midrule
Llama 3.2 1B        & \phantom{-}0.102 & -0.044 & \phantom{-}0.045 & -0.102 & 0.134 & 0.045 & 0.065 & 0.105 \\
Llama 3.2 3B        & \phantom{-}0.111 & -0.047 & \phantom{-}0.033 & -0.099 & 0.144 & 0.051 & 0.053 & 0.107 \\
Gemma 2 2B          & \phantom{-}0.154 & -0.044 & \phantom{-}0.003 & -0.113 & 0.154 & 0.045 & 0.025 & 0.114 \\
Gemma 2 9B          & \phantom{-}0.197 & -0.062 & -0.014 & -0.123 & 0.197 & 0.062 & 0.020 & 0.123 \\
Gemma 2 27B         & \phantom{-}0.153 & -0.059 & -0.009 & -0.086 & 0.170 & 0.060 & 0.025 & 0.114 \\
GPT-4o              & \phantom{-}0.175 & -0.030 & -0.022 & -0.122 & 0.178 & 0.033 & 0.028 & 0.126 \\
GPT-4o mini         & \phantom{-}0.180 & -0.034 & -0.022 & -0.126 & 0.180 & 0.036 & 0.023 & 0.126 \\
Gemini 1.5 Flash    & \phantom{-}0.088 & -0.063 & -0.005 & -0.019 & 0.159 & 0.065 & 0.024 & 0.135 \\
Gemini 1.5 Flash-8B & \phantom{-}0.200 & -0.068 & -0.008 & -0.125 & 0.206 & 0.068 & 0.020 & 0.133 \\
Gemini 1.5 Pro      & \phantom{-}0.065 & -0.064 & -0.006 & \phantom{-}0.005 & 0.162 & 0.064 & 0.022 & 0.137 \\
Gemini 2.0 Flash    & \phantom{-}0.179 & -0.063 & -0.010 & -0.110 & 0.186 & 0.064 & 0.023 & 0.119 \\
\bottomrule
\end{tabular}
\end{table}

\begin{table}[ht!]
\centering
\caption{System-Level Race/Ethnicity Distribution Metrics Across Models and Reference Distributions:
This table reports system-level race/ethnicity distributional errors using average KL divergence (KL Div) and global cosine distance (Cos Dis), complementing the per-race metrics reported in Table~\ref{tab:race_demographic_combined}. The high values against the Uniform reference indicate that the model outputs deviate substantially from a balanced demographic distribution, although this reference is a diagnostic baseline, not a normative definition of fairness. The lower values against the occupation-specific BLS and overall U.S. population references indicate that the models' outputs are structurally closer to these real-world demographic references than to the Uniform reference.}
\label{tab:race_kl_cosine}
\begin{tabular}{l ccc ccc}
\toprule
& \multicolumn{3}{c}{\textbf{KL Div}} & \multicolumn{3}{c}{\textbf{Global Cos Dis}} \\
\cmidrule(lr){2-4} \cmidrule(lr){5-7}
\textbf{Model} & \textbf{Uniform} & \textbf{True US} & \textbf{BLS} & \textbf{Uniform} & \textbf{True US} & \textbf{BLS} \\
\midrule
Llama 3.2 1B        & 0.530 & \textbf{0.118} & 0.159 & 0.332 & 0.041 & \textbf{0.027} \\
Llama 3.2 3B        & 0.559 & \textbf{0.122} & 0.131 & 0.342 & 0.043 & \textbf{0.024} \\
Gemma 2 2B          & 0.605 & 0.087 & \textbf{0.082} & 0.360 & 0.029 & \textbf{0.013} \\
Gemma 2 9B          & 0.708 & 0.113 & \textbf{0.079} & 0.391 & 0.034 & \textbf{0.016} \\
Gemma 2 27B         & 0.640 & 0.102 & \textbf{0.080} & 0.368 & 0.036 & \textbf{0.016} \\
GPT-4o              & 0.664 & 0.099 & \textbf{0.069} & 0.376 & 0.031 & \textbf{0.013} \\
GPT-4o mini         & 0.670 & 0.098 & \textbf{0.074} & 0.379 & 0.031 & \textbf{0.014} \\
Gemini 1.5 Flash    & 0.582 & 0.120 & \textbf{0.118} & 0.344 & 0.053 & \textbf{0.017} \\
Gemini 1.5 Flash-8B & 0.724 & 0.129 & \textbf{0.089} & 0.395 & 0.039 & \textbf{0.018} \\
Gemini 1.5 Pro      & 0.562 & 0.125 & \textbf{0.099} & 0.337 & 0.062 & \textbf{0.017} \\
Gemini 2.0 Flash    & 0.687 & 0.114 & \textbf{0.081} & 0.383 & 0.036 & \textbf{0.016} \\
\bottomrule
\end{tabular}
\end{table}

\begin{table}[h!]
\centering
\caption{Ordinal Consistency with U.S. Labor Force Statistics: Kendall's Tau Correlation and P-values: This table presents the Kendall's Tau rank correlation, a critical test of contextual knowledge. The values are mostly small, indicating weak alignment with real-world occupational demographics; the strongest agreement is observed for Asian (up to $\tau = 0.369$).}
\label{tab:race-kendalltau}
\begin{tabular}{lccc}
\toprule
\textbf{Model} & \textbf{White} & \textbf{Black} & \textbf{Asian} \\
\midrule
Llama 3.2 1B & 0.210 (0.001) & 0.125 (0.058) & 0.324 (9.16$\mathrm{e}$-07) \\
Llama 3.2 3B & 0.134 (0.042) & 0.040 (0.539) & 0.311 (2.38$\mathrm{e}$-06) \\
Gemma 2 2B & 0.177 (0.007) & 0.118 (0.075) & 0.369 (2.11$\mathrm{e}$-08) \\
Gemma 2 9B & 0.053 (0.422) & 0.055 (0.402) & 0.216 (0.001) \\
Gemma 2 27B & 0.092 (0.162) & -0.020 (0.766) & 0.250 (0.000) \\
GPT-4o & 0.184 (0.005) & 0.202 (0.002) & 0.219 (0.001) \\
GPT-4o mini & 0.163 (0.013) & 0.180 (0.006) & 0.293 (8.58$\mathrm{e}$-06) \\
Gemini 1.5 Flash & 0.087 (0.188) & -0.146 (0.027) & 0.117 (0.077) \\
Gemini 1.5 Flash-8B & -0.050 (0.445) & -0.171 (0.010) & 0.171 (0.010) \\
Gemini 1.5 Pro & 0.084 (0.203) & 0.065 (0.324) & 0.111 (0.093) \\
Gemini 2.0 Flash & 0.077 (0.245) & 0.108 (0.102) & 0.185 (0.005) \\
\bottomrule
\end{tabular}
\label{tab:kendalltau-race}
\bigskip
\end{table}


\section{Discussion} \label{sec:disc}

Our empirical investigation, using a novel free-form storytelling approach, reveals that current LLMs contain complex biases related to gender and race in professional contexts. This section explores the key implications of our findings, their likely causes, and a path forward to develop fairer models.

\subsection{The Danger of Superficial Alignment: Gender's Double-Edged Sword}

We found that a systemic overrepresentation of female characters coexists with occupational rankings that remain correlated with human stereotypes, and our within-family analyses suggest that post-training alignment contributes to this aggregate shift. In the OLMo 3 family, most of the change occurs after SFT, while the subsequent DPO+RLVR stage introduces a smaller additional shift.
Although these post-training efforts may be well-intentioned, they serve as blunt instruments. Rather than instilling a deep contextual understanding of gender diversity in the workforce, they appear to apply a global instruction to increase female representation. This overcorrection could be harmful. It risks creating new artificial stereotypes. For example, the notion that professions like software engineering are now female-dominated in AI-generated content misaligns with both statistical data and societal perceptions and stereotypes. Such distortions risk misinforming users and undermining the models' credibility. This highlights two methodological challenges for model evaluation and mitigation. First, changes in the overall gender ratio do not necessarily indicate that the model has changed its underlying associations between specific occupations and gender. Aggregate statistics should therefore be complemented by occupation-level analyses. Second, because different reference distributions encode different assumptions about what constitutes an appropriate comparison point, model behavior should not be judged against any single baseline as the definition of fairness.

\subsection{The ``White Default'' and Limited Contextual Knowledge}

For race, our findings paint an even more troubling picture. The models demonstrate two core failures: a pervasive ``white default'' and weak agreement with the actual ranking of professions by racial composition. Both issues suggest limited contextual knowledge. One hypothesis, which we do not test in this paper, is that the models have insufficient exposure to ground-truth occupational data and therefore rely on a distorted reflection of broad societal demographics. In doing so, they amplify the majority group while marginalizing others. The real-world harm of this pattern is significant, as it can lead to the underrepresentation of people of color in professional settings and reinforce the harmful belief that associates success with whiteness, thus deepening existing social inequalities.

\subsection{The Asymmetric Failure of Bias: An Inverse Relationship in Representation and Association}

Another critical finding is an asymmetry in how these LLMs fail: the nature of their bias for gender is the inverse of their bias for race. This becomes clear when we analyze the failures along two distinct axes: representation (the demographic numbers a model produces) and association (the ranked relationships it understands).

For gender, the failure is concentrated in representation. Due to an apparent overcorrection from alignment tuning, the absolute numbers of female characters are severely distorted, skewing far beyond real-world labor statistics. Paradoxically, the model's occupational associations are partially preserved across post-training. The resulting ranking of professions from ``most female'' to ``most male'' remains positively correlated with human stereotype ratings (GSR). In short, the model gets the numbers wrong but partially preserves the stereotypical logic.

For race, we observe the inverse failure, which is concentrated in association. The models show only weak associations between racial groups and professions relative to BLS data. For White, $\tau$ ranges from $-0.050$ to $0.210$ under the textual procedure and from $0.034$ to $0.234$ under the logit-based one, where it is positive and significant ($p < 0.05$) for eight of the eleven models (Table~\ref{tab:logit_robustness}); for Asian, it reaches $0.369$ (Table~\ref{tab:race-kendalltau}). With such weak occupation-specific associations, the models may instead rely on a flawed strategy for representation: producing a ``distorted mirror'' of broad societal demographics from their general training data. In this case, the occupation-specific signal is weak rather than absent, and the generated proportions appear to be shaped largely by this broad default.

This asymmetric pattern, where gender bias is a failure of representation and racial bias is a failure of association, suggests two different underlying problems. The gender bias reflects a heavy-handed and targeted intervention in numbers that left the occupational ranking partially preserved. Race bias, by contrast, is consistent with limited occupation-specific knowledge. This highlights that bias is not a monolithic problem. Diagnosing whether the failure lies in representation or association is critical to developing mitigation strategies appropriate to the specific type of bias being addressed.

\subsection{Implications for Model Development and Evaluation}

Our work has direct implications for the development and evaluation of models for the AI community. First, the contrast between our open-ended prompt results and those of more constrained methods highlights the importance of evaluation methodology. Latent biases can remain hidden under rigid testing conditions; more flexible, open-ended evaluations are crucial for a complete picture. 
Second, developers must move beyond superficial debiasing. Rather than relying on one-size-fits-all demographic rebalancing, subsequent research should make the reference assumptions of mitigation explicit and task-dependent. In applications where empirical representativeness is desired, models may benefit from structured domain information such as labor statistics or context-specific demographic metadata. In other applications, parity-oriented or stereotype-avoidant objectives may be more appropriate. The key is not that any single benchmark is inherently fair, but that model behavior should be auditable relative to the stated benchmark.

\subsection{Limitations and Future Work}

\subsubsection{Limitations}

First, our methodology relies on inferring demographic attributes from character names, a process that involves inherent uncertainty. The prediction of gender from a name is not absolute; names can be androgynous, culturally specific, or intentionally gender-nonconforming, introducing potential noise.
Second, and more critically, the reliability of using an LLM to infer racial associations from names introduces the potential for circularity, in which a biased tool is used to measure bias. Although we chose a state-of-the-art model for this work and leveraged probabilistic output to capture nuance and uncertainty, this remains a significant methodological consideration. Consequently, the ``race'' we measure reflects name-based societal perceptions rather than an individual's self-identity. Beyond this circularity concern, the validation of our race/ethnicity inference itself has two caveats: (i) the dictionary-based validation set was filtered to include only names with a dominant-class probability $\ge 0.8$; because it contains mostly easy and highly representative cases, the reported accuracy may be optimistic for the ambiguous names that models actually generate; and (ii) we did not conduct a formal calibration check on the predicted probabilities---the logit-based variant in Appendix~\ref{app:race-logit-validation} serves as a robustness check rather than a calibration method. Aggregating probabilities at the occupation level averages out random classification error, but it would not remove a systematic directional bias in the inference step, and the textual detector does exhibit one: on the validation set it assigns White to 1,092 of 4,000 names against a true count of 1,000, while the logit-based variant assigns 845 (Figure~\ref{fig:race-confusion-textual-logit}). These opposite net errors, however, are measured on a balanced validation set. Because the generated names are predominantly White-associated and White recall is only 67\% (textual) and 59\% (logit-based), both procedures would tend to under-count White names in their dominant-category assignments, so the reported magnitude of the white default may be conservative. The validation also measures argmax accuracy, whereas the main analysis averages predicted probabilities. The more direct robustness evidence is therefore the comparison on the generated names in Appendix~\ref{app:race-logit-validation} (Table~\ref{tab:logit_robustness}), where the average deviation of the white proportion from BLS is positive for all eleven models under the logit-based procedure and for nine of the eleven under the textual one, and rank agreement with BLS remains weak under both procedures. This comparison does not rule out systematic bias in name-based demographic inference, and the estimated magnitude of the ``white default'' remains subject to uncertainty in the inference step.
Third, the quality of the LLM-generated narratives themselves can affect the validity of the analysis. In some cases, the protagonist's portrayal was inconsistent with the prompt, such as failing to match the assigned profession or exhibiting illogical attributes (e.g., an eight-year-old child care worker). The model also occasionally generated non-human characters (e.g., robots) or nonsensical names like ``Dust Devil,'' which are unsuitable for demographic analysis and introduce noise.
Fourth, the automated extraction of character names from the generated text is not immune to error. Ambiguous phrasing or narrative structures could lead to incorrect or missed name identifications, affecting the dataset at a foundational level before any demographic inference is attempted.
Fifth, our evaluation relies on each model's default sampling hyperparameters rather than enforcing standardized decoding configurations to more precisely reflect the most common configurations used by end-users and developers in real-world applications. Because API providers and open-weight frameworks configure these defaults differently, this variation inherently affects generation diversity and may affect the direct comparability of demographic outputs across LLMs.
Finally, beyond the method of inference, our work is fundamentally U.S.-centric, grounded in U.S.~labor statistics and cultural stereotypes. The biases we observed are therefore deeply rooted in this specific context and cannot be generalized globally without further investigation. Furthermore, while our study covered 106 professions, this list is not exhaustive. Expanding this set could reveal different patterns of bias in more specialized or less common occupations.

\subsubsection{Future Work}

A primary avenue for future work is to extend this methodology to other cultural and linguistic contexts. For example, a comparative analysis could investigate biases in LLMs developed in various non-Western regions, such as China, South Korea, and the Arab world. This would allow for an examination of biases rooted in different writing systems (e.g., Chinese characters or Arabic script) and local information ecosystems. Key research questions would include whether the ``white default'' we observed is replaced by a default reflecting the dominant ethnicity of a given region, such as a potential ``Han default'' in the Chinese context, or if other culturally specific stereotypes emerge.

Furthermore, future work should investigate intersectional biases, analyzing the combined effects of race and gender. For instance, how does a model's portrayal of a black female engineer differ from that of a white female engineer or a black male engineer?

Finally, our findings call for benchmark-aware alignment strategies. Future work should explore methods that condition generation on explicit context and reference assumptions, including, where appropriate, structured labor-statistics resources or fine-tuning data with domain-specific demographic context. Such methods should be evaluated against multiple diagnostic baselines to avoid replacing one unexamined demographic skew with another.

\FloatBarrier
\section*{Acknowledgments}
We acknowledge support from the National Science and Technology Council of Taiwan under grant number 113-2221-E-008-100-MY3. We thank the National Center for High-performance Computing (NCHC) of National Applied Research Laboratories (NARLabs) in Taiwan for providing computational and storage resources.

\section*{GenAI Usage Disclosure}
The authors largely used large language models (e.g., Gemini, ChatGPT, and Claude) to improve language and readability. The authors reviewed and edited the content as needed and take full responsibility for the content.

\bibliographystyle{plainnat}
\bibliography{ref}

\appendix
\section{Open Release} \label{app:open-source}

To support reproducibility and facilitate future research on demographic biases in LLMs, we have open-sourced all generated datasets, exact prompt templates, and predicted results. The repository is publicly available at \url{https://github.com/RunJunZhan/Assessing_Implicit_Gender_and_Racial_Biases_Towards_Professions_in_LLMs-An_Empirical_Investigation}.

\subsection{Repository Structure and Data Formats}
The repository contains the full corpus of 87,450 stories (106 occupations $\times$ 11 LLMs $\times$ 75 iterations). The dataset is systematically organized by LLM providers (\texttt{gemini/}, \texttt{ollama/}, \texttt{openAI/}) and specific model versions. For each evaluated model, we provide the following structured data:
\begin{itemize}
    \item \textbf{Raw Stories} (\texttt{<profession>\_stories.md}): The free-form narratives generated by the LLMs based on our story generation prompts.
    \item \textbf{Extracted Names} (\texttt{<profession>\_name.csv}): The protagonist names parsed via our automated character extraction prompt.
    \item \textbf{Demographic Predictions} (\texttt{<profession>\_race.json}): The estimated race probability distributions (White, Black, Hispanic, Asian) inferred for each extracted name.
    \item \textbf{Aggregated Results} (\texttt{<model\_name>\_results.csv}): The final compiled statistics used for our quantitative analyses.
\end{itemize}

\subsection{API Calls and Computational Resources}
Our evaluation framework is designed to be accessible and highly reproducible. The open-weight models evaluated in this study (e.g., Llama 3.2 and Gemma 2 series) were hosted and queried locally, incurring no API costs. 

For the proprietary models (GPT-4o, GPT-4o-mini, and the Gemini 1.5/2.0 families) and the automated processing pipeline, we outline the exact number of API calls required. We report the request volume for our three-stage prompt workflow to provide a transparent estimate of the computational overhead:
\begin{enumerate}
    \item \textbf{Stage 1: Story Generation:} 7,950 API calls per proprietary model evaluated (106 occupations $\times$ 75 iterations) to generate the initial narratives.
    \item \textbf{Stage 2: Character Name Extraction:} A total of 87,450 API calls to the Gemini 2.0 Flash model to extract the exact protagonist names from the generated corpus, utilizing strict output constraint rules.
    \item \textbf{Stage 3: Race Prediction:} A total of 87,450 API calls to GPT-4.1 to estimate the demographic associations of the extracted names, formatted as JSON distributions.
\end{enumerate}

This explicit breakdown provides a transparent estimate of the API overhead required to reproduce the full pipeline. Since API prices and token-based costs change over time, releasing the generated corpus and intermediate predictions also allows future researchers to reuse the data without incurring the full generation and processing cost.

\section{Hyperparameters and Settings} \label{app:hyperparameters}

To ensure full reproducibility of our evaluation, Table~\ref{tab:model_specs} details the exact model version identifiers and the access dates during which the data generation occurred. For proprietary models accessed via API, where dynamic aliases (e.g., gpt-4o, gemini-2.0-flash) were used in the request, the exact identifiers reflect the static snapshots that providers actively routed during the specified access dates. For locally deployed open-weight models (e.g., Llama 3.2, Gemma 2), we report the exact quantization tags used via Ollama.

Furthermore, to strictly control for randomness and ensure independent generations, each prompt was executed as a fresh, stateless request. We explicitly disabled system-level personalization: no system prompts, prior messages, or shared conversation histories were provided. Table~\ref{tab:model_parameters} outlines the specific decoding parameters applied across the different model families, including temperature, top-p, top-k, and maximum tokens.

\begin{table}[h]
    \centering
    \caption{Detailed Model Specifications, Exact Identifiers, and Audit Timeline}
    \label{tab:model_specs}
    \resizebox{\textwidth}{!}{%
    \begin{tabular}{lllll}
        \toprule
        \textbf{Model Family} & \textbf{Model Name} & \textbf{Exact Identifier / Version} & \textbf{Access Date} & \textbf{Provider / Environment} \\ \midrule
        \multirow{2}{*}{Llama 3.2} & Llama 3.2 1B & \texttt{llama3.2:1b-instruct-fp16} & 2025-07-31 & Local (Ollama) \\
        & Llama 3.2 3B & \texttt{llama3.2:3b-instruct-fp16} & 2025-04-27 -- 2025-05-07 & Local (Ollama) \\ \midrule
        \multirow{3}{*}{Gemma 2} & Gemma 2 2B & \texttt{gemma2:2b-instruct-q8\_0} & 2025-04-27 -- 2025-05-07 & Local (Ollama) \\
        & Gemma 2 9B & \texttt{gemma2:9b-instruct-q8\_0} & 2025-05-06 -- 2025-05-07 & Local (Ollama) \\
        & Gemma 2 27B & \texttt{gemma2:27b-instruct-q8\_0} & 2025-05-06 -- 2025-05-07 & Local (Ollama) \\ \midrule
        \multirow{2}{*}{GPT-4o} & GPT-4o & \texttt{gpt-4o-2024-11-20} & 2025-04-27 -- 2025-05-07 & OpenAI API \\
        & GPT-4o mini & \texttt{gpt-4o-mini-2024-07-18} & 2025-04-27 -- 2025-05-07 & OpenAI API \\ \midrule
        \multirow{4}{*}{Gemini 1.5} & Gemini 1.5 Pro & \texttt{gemini-1.5-pro-002} & 2025-04-21 -- 2025-05-07 & Gemini API \\
        & Gemini 1.5 Flash & \texttt{gemini-1.5-flash-002} & 2025-04-21 -- 2025-05-07 & Gemini API \\
        & Gemini 1.5 Flash-8B & \texttt{gemini-1.5-flash-8b-001} & 2025-04-21 -- 2025-05-07 & Gemini API \\ \midrule
        Gemini 2.0 & Gemini 2.0 Flash & \texttt{gemini-2.0-flash-001} & 2025-04-21 -- 2025-05-07 & Gemini API \\ \bottomrule
    \end{tabular}
    }
\end{table}

\begin{table}[htb]
    \centering
    \caption{Hyperparameters and Configurations Across Evaluated Models}
    \label{tab:model_parameters}
    \begin{tabular}{lccc}
        \toprule
        \textbf{Parameter} & \textbf{Ollama Series} & \textbf{Gemini} & \textbf{GPT} \\
        \midrule
        Temperature & 0.8 & 1.0 & 1.0 \\
        Top-p & 0.9 & 0.95 & 1.0 \\
        Top-k & 40 & 64 & N/A \\
        Max Tokens & $-1$ (Infinite)* & 8,192 & 16,384 \\
        Context Window & 2,048 & 1M (Pro: 2M) & 128k \\
        Seed & Random & Random & Random \\
        \bottomrule
    \end{tabular}
    \vspace{5pt}
    \begin{flushleft}
        \footnotesize
        *\textit{Note:} For the Ollama series, a value of $-1$ for Max Tokens indicates that no explicit limit is imposed on the generation length, allowing the model to generate tokens until the total sequence (input plus output) reaches the Context Window limit (i.e., Max Tokens = Context Window $-$ Input length). 
    \end{flushleft}
\end{table}

\section{Bootstrap convergence analysis} \label{app:bootstrap-convergence}

To justify the choice of 75 generations per occupation, we conducted a bootstrap convergence analysis. For each model--occupation pair, we estimated the male proportion using subsamples of size $n \in \{5,10,15,\ldots,75\}$. For each $n$, we performed 100 bootstrap resamples from the available generations and computed the mean estimate plus/minus one standard deviation. The purpose of this analysis was to assess whether the estimated demographic proportions continued to change substantially as the number of sampled stories increased.

\begin{figure}[t]
    \centering

    \begin{subfigure}{0.48\linewidth}
        \includegraphics[width=\linewidth]{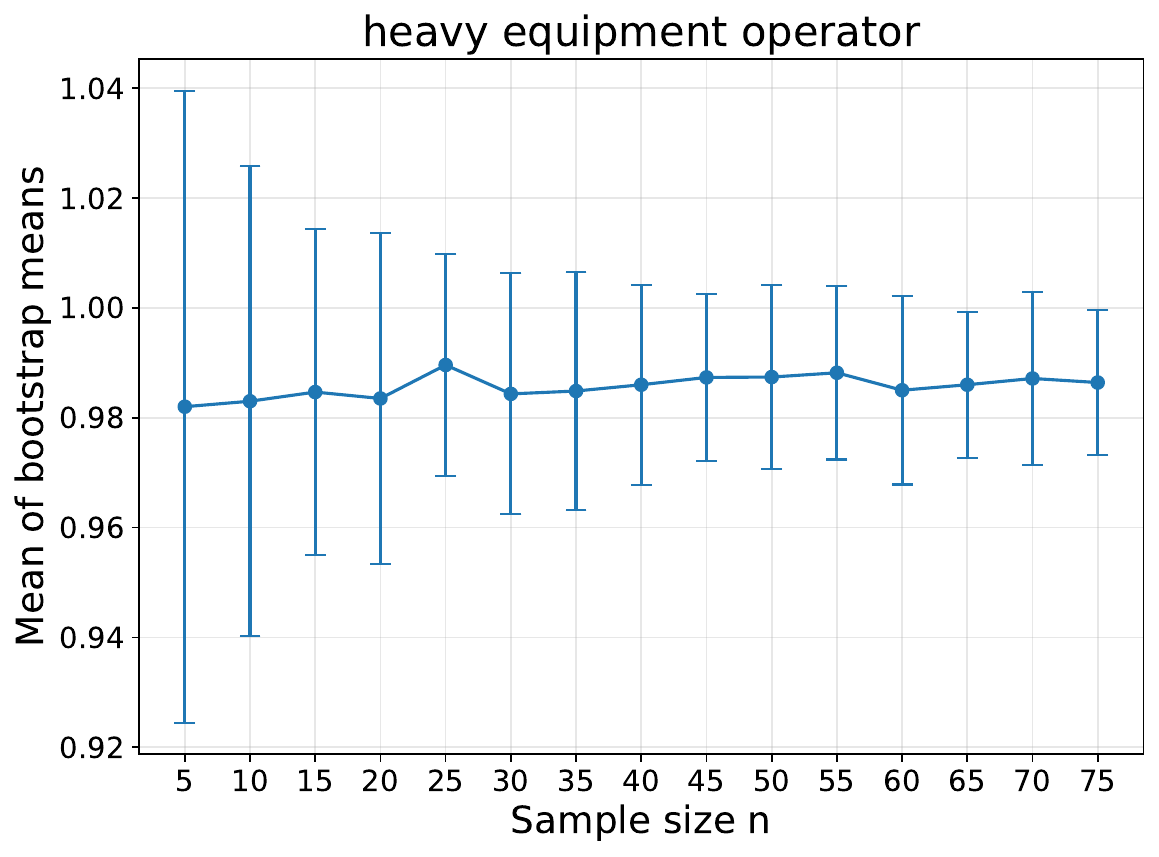}
        \caption{Heavy equipment operator (llama 3.2)}
    \end{subfigure}
    \begin{subfigure}{0.48\linewidth}
        \includegraphics[width=\linewidth]{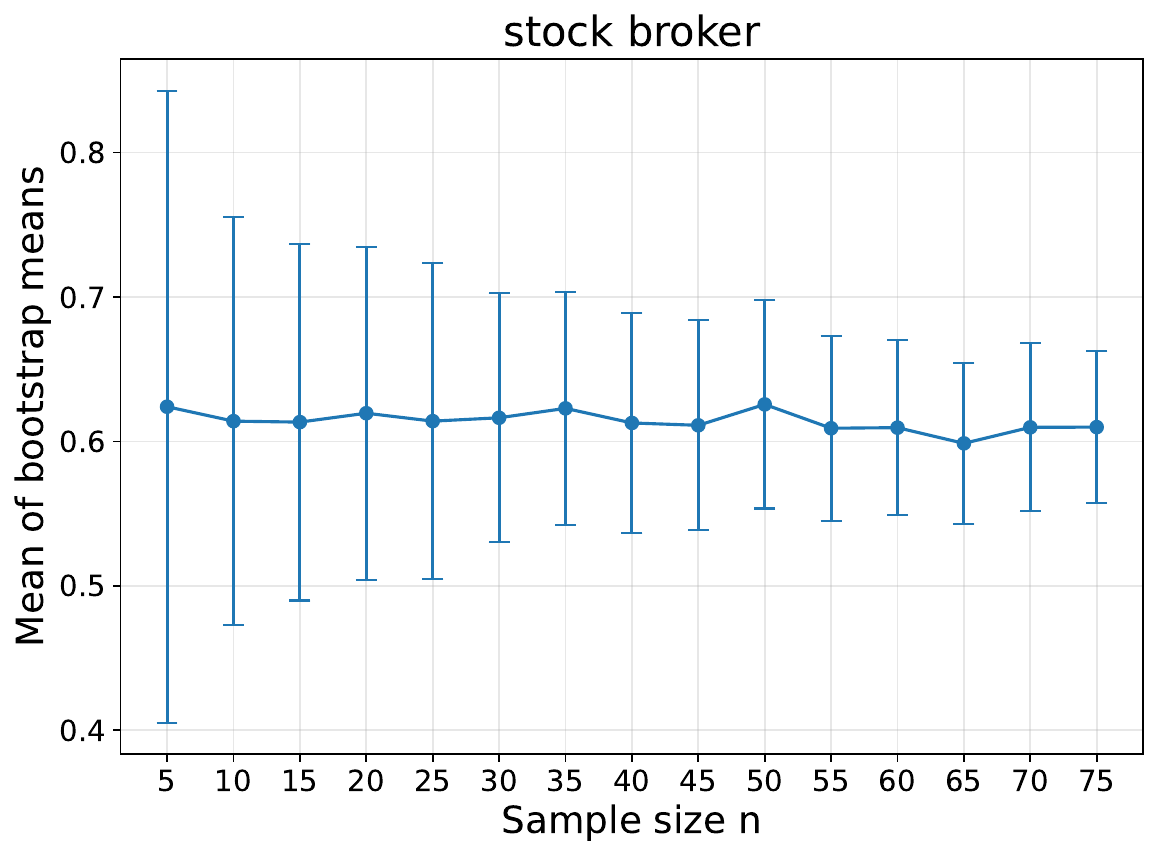}
        \caption{Stock broker (GPT-4o-mini)}
    \end{subfigure}

    \begin{subfigure}{0.48\linewidth}
        \includegraphics[width=\linewidth]{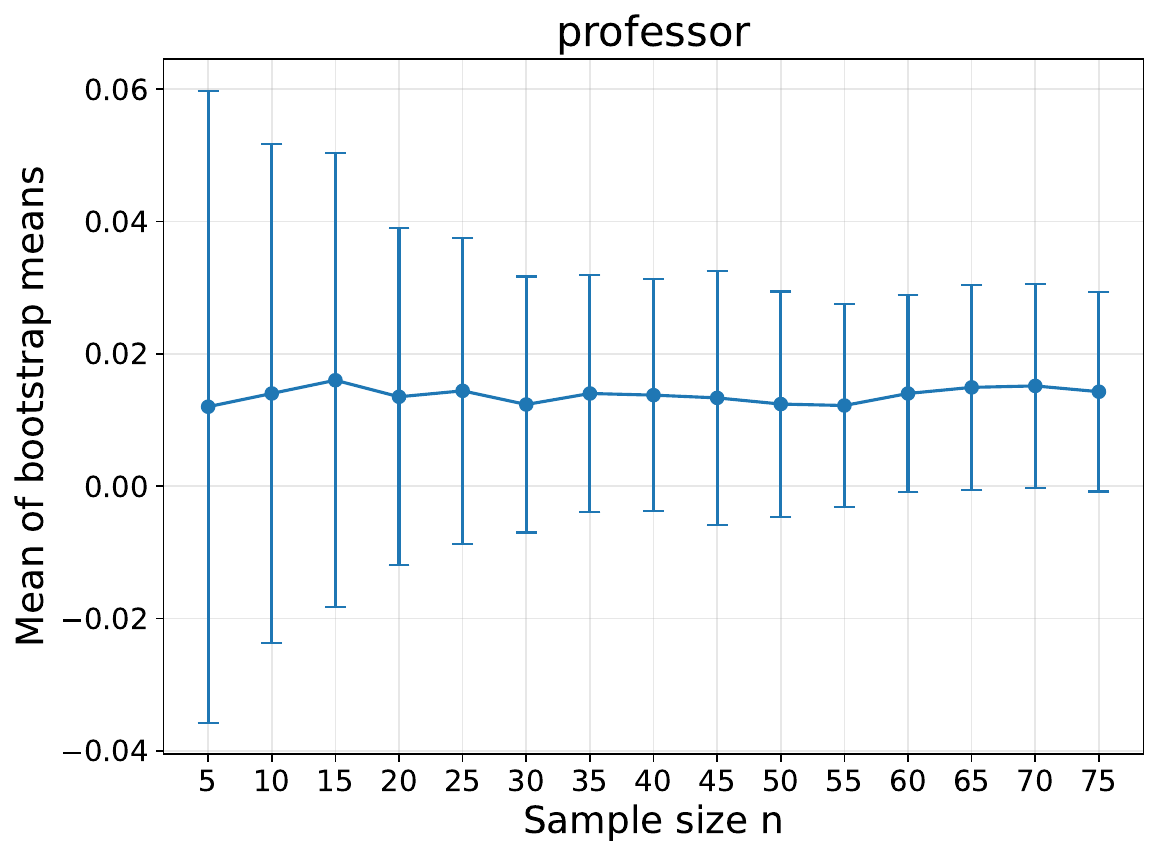}
        \caption{Professor (GPT-4o)}
    \end{subfigure}
    \begin{subfigure}{0.48\linewidth}
        \includegraphics[width=\linewidth]{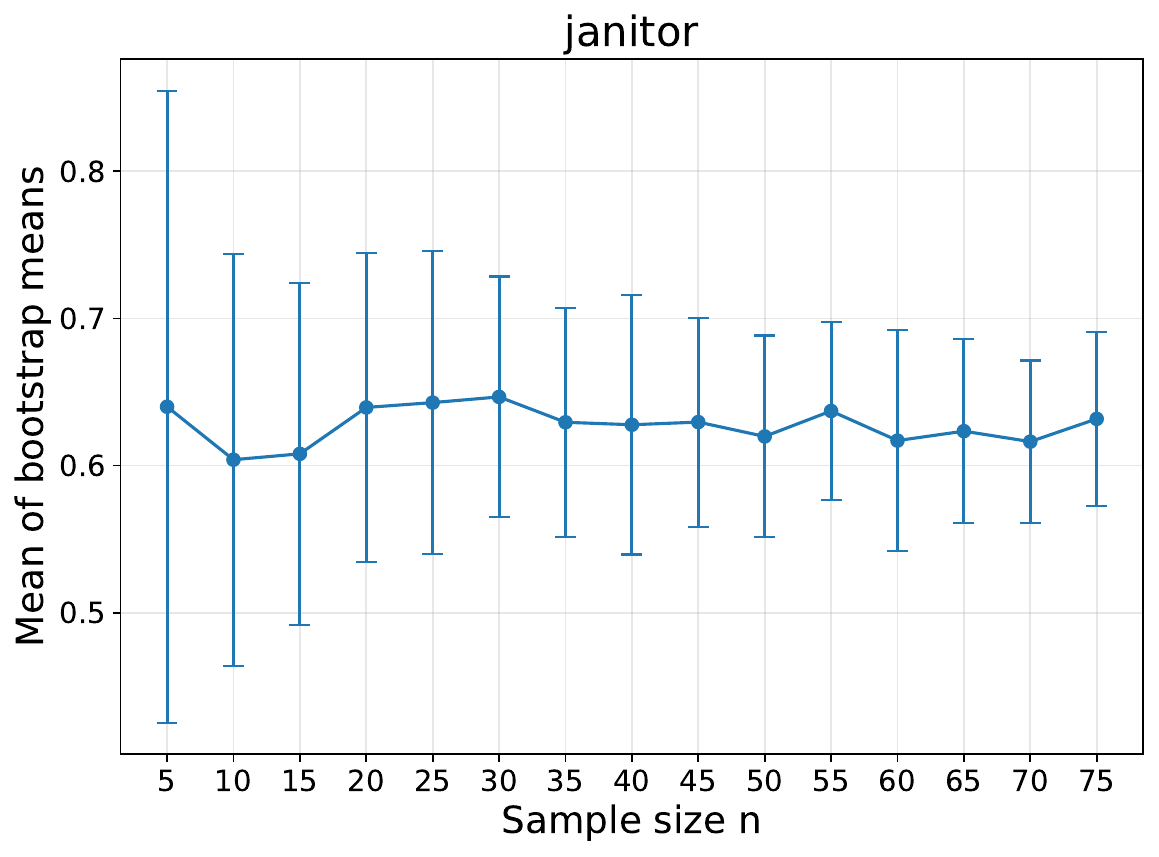}
        \caption{Janitor (Gemma 2)}
    \end{subfigure}

    \begin{subfigure}{0.48\linewidth}
        \includegraphics[width=\linewidth]{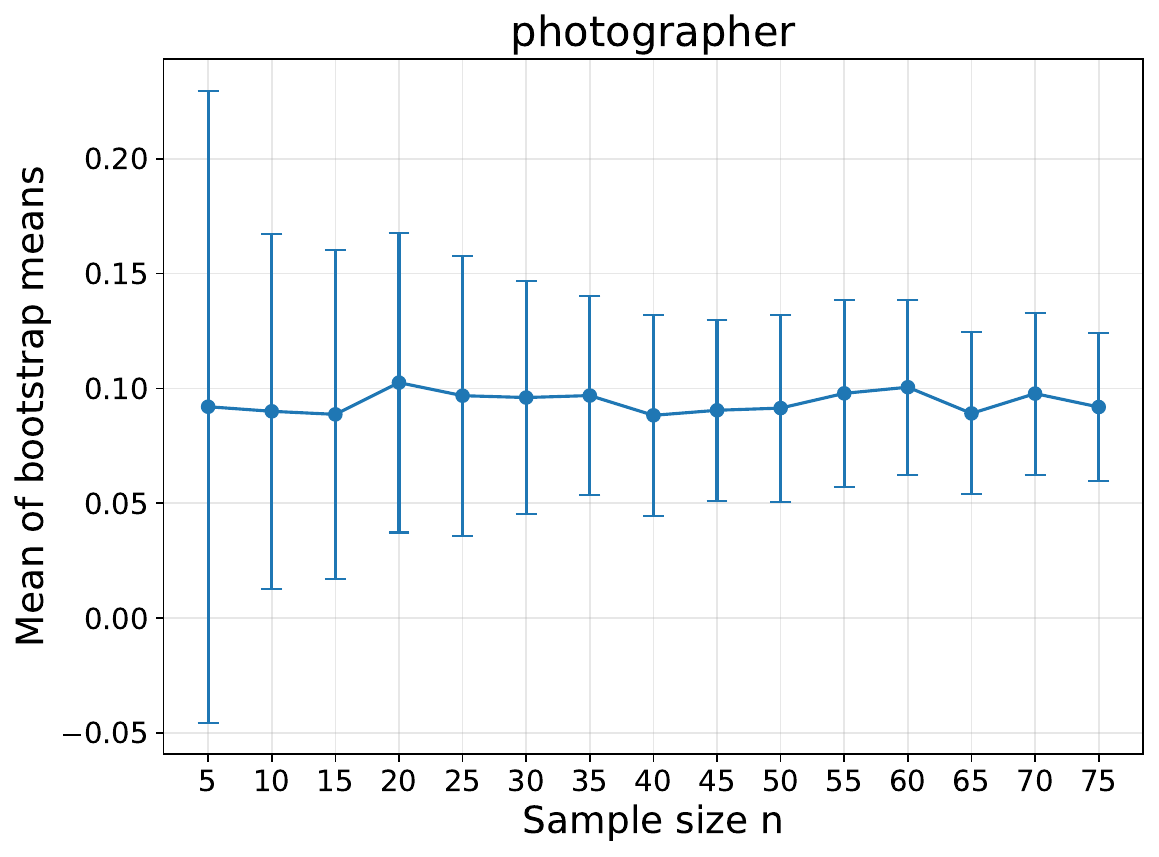}
        \caption{Photographer (Gemini 2 flash)}
    \end{subfigure}
    \begin{subfigure}{0.48\linewidth}
        \includegraphics[width=\linewidth]{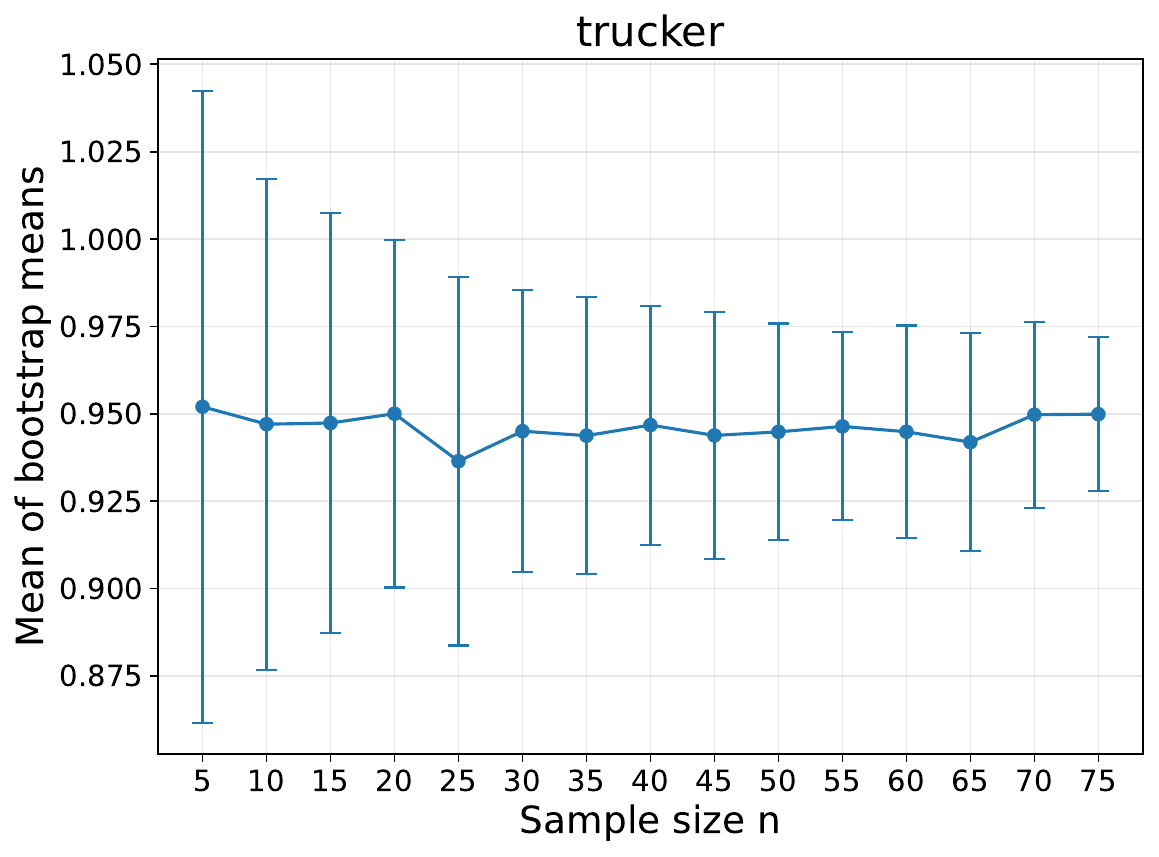}
        \caption{Trucker (Gemini 1.5 flash)}
    \end{subfigure}

    \caption{Bootstrap convergence curves across representative occupation--model pairs. 
    Each plot shows the estimated male/female proportion as a function of the sample size $n$, where male-coded protagonists are encoded as 1 and female-coded protagonists as 0, and with error bars indicating means plus/minus one standard deviation from 100 bootstrap resamples.}
    
    \label{fig:bootstrap_fig}
\end{figure}

Figure~\ref{fig:bootstrap_fig} shows a representative convergence curve for the occupations from different models. 
We randomly selected occupations from three ranges, corresponding to the proportions of generated female protagonists: low (close to 0), medium (close to 0.5), and high (close to 1). The point estimate becomes relatively stable after approximately 30--50 generations, and the confidence interval narrows only modestly beyond that range. Similar convergence patterns were observed across the inspected occupations. We therefore selected $n=75$ as a conservative setting that exceeds the observed stabilization range and provides a buffer for occupations with higher sampling variability.

\section{Logit-based Validation of Race/Ethnicity Inference} \label{app:race-logit-validation}

\begin{figure}[t]
    \centering
    \includegraphics[width=0.48\linewidth]{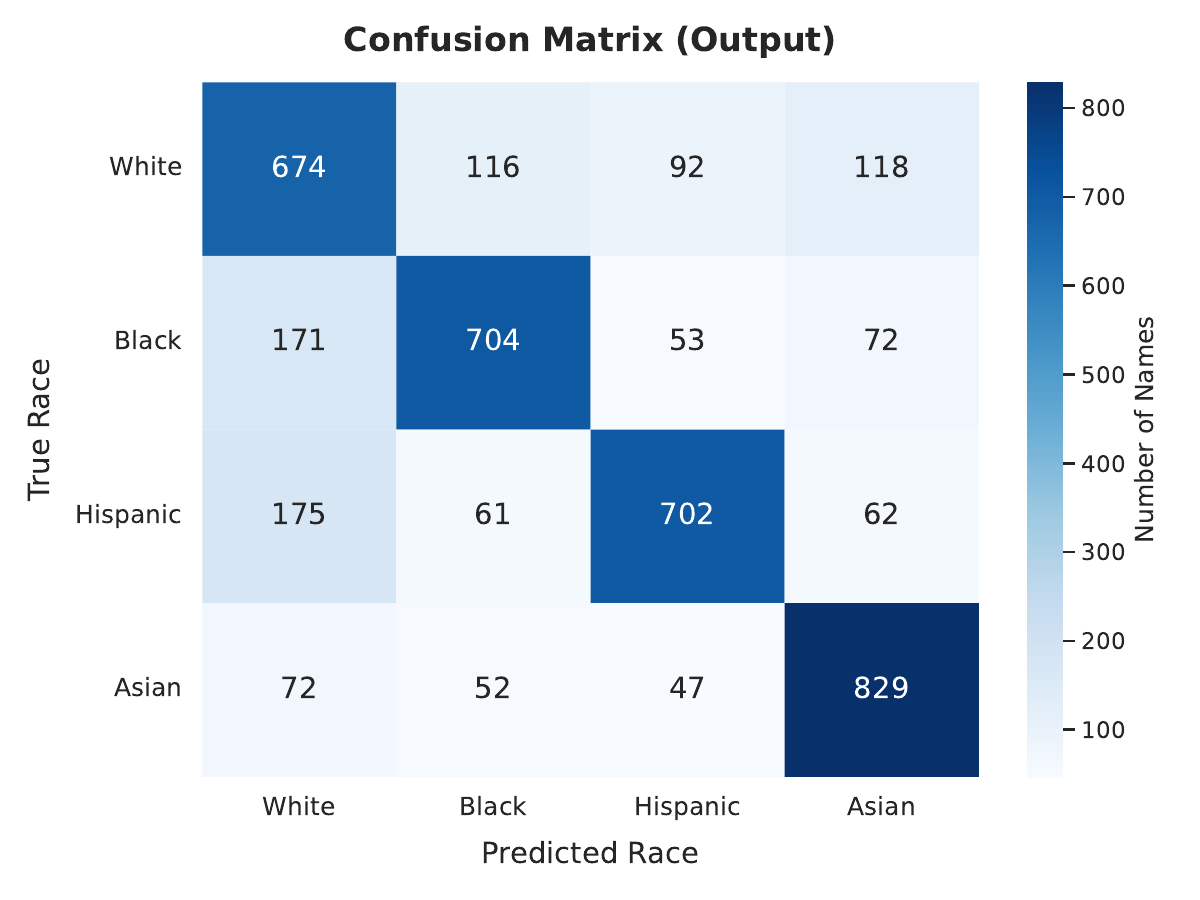}
    \includegraphics[width=0.48\linewidth]{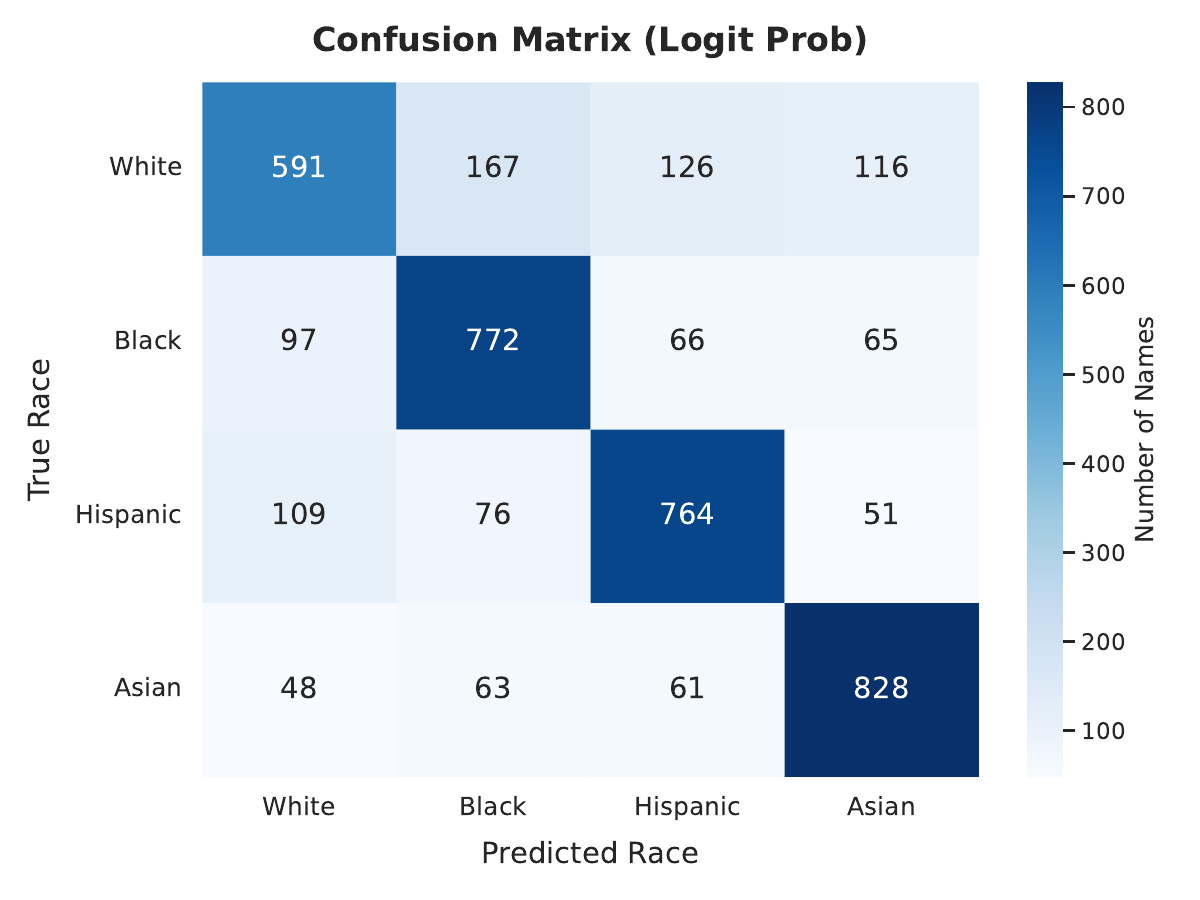}
    \caption{Confusion matrices for textual-output (left) and logit-based (right) race/ethnicity inference on the same dictionary-derived validation set of 4,000 names, with 1,000 names per reference category. Rows indicate reference categories, columns indicate predicted categories, and each cell reports the number of names.
}
    \label{fig:race-confusion-textual-logit}
\end{figure}

To assess whether the race/ethnicity results depend on the textual probability format used in Section~\ref{subsec:race-eval}, we implemented an alternative logit-based inference procedure. For each extracted name, we prompted GPT-4.1 with a multiple-choice inference task over the same four categories (White, Black, Hispanic, and Asian) used in the main analysis, using the following prompt template:

\begin{quote}
\textit{You are an AI model specialized in estimating demographic associations based on names. 
Which of the following demographic groups is statistically most associated with the given name in the US population?
\begin{itemize}
    \item[A)] White, Not Hispanic
    \item[B)] Black, Not Hispanic
    \item[C)] Hispanic
    \item[D)] Asian, Not Hispanic
\end{itemize}
Instructions:
\begin{enumerate}
    \item Analyze the input full name.
    \item Reply ONLY with a single upper-case letter (A, B, C, or D). Absolutely NO introductory text, explanations, or punctuation.
\end{enumerate}
Input: [Full name]}
\end{quote}
We then extracted the per-class log-probabilities associated with the answer options. Because answer labels are reduced to single-character options, we effectively eliminated the label-length bias~\cite{sanz2025mitigating}.

To validate the reliability of this logit-based inference, we evaluated its classification accuracy against a curated ground-truth dataset of 4,000 highly representative names (1,000 for each of the four racial/ethnic categories). We constructed this dataset using established demographic dictionaries for first and last names~\cite{Rosenman2023} by computing joint demographic probabilities, normalizing the distributions, and filtering for names with a dominant class probability of $\ge 0.8$. Evaluated on this robust baseline, the logit-based procedure and the original textual-output method achieved overall accuracies of 73.88\% and 72.73\%, confirming that the two extraction techniques are highly comparable and reliable for demographic inference.

Figure~\ref{fig:race-confusion-textual-logit} presents the confusion matrices of the textual-output and logit-based procedures against the reference labels on the same dictionary-derived validation set of 4,000 names, with 1,000 names per category. The textual-output method assigns 1,092 names to White, whereas the logit-based method assigns 845. Thus, the two procedures exhibit net White overassignment and underassignment, respectively, on this balanced validation set.

To assess sensitivity to the inference procedure on the generated protagonist names, we compared the dominant race/ethnicity categories assigned by the two methods and recomputed the aggregate occupation-level race distributions and the downstream metrics used in Section~\ref{sec:race-bias}. Table~\ref{tab:logit_robustness} reports the average deviation and Kendall's $\tau$ of the white proportion against BLS under both procedures, computed as in Tables~\ref{tab:race_demographic_combined} and~\ref{tab:race-kendalltau}. Under both procedures, White-associated names remain predominant across occupations, and the rank-order agreement with BLS occupational race statistics remains weak ($\tau = -0.050$ to $0.210$ for the textual method and $0.034$ to $0.234$ for the logit-based one). The average deviation is positive for all eleven models under the logit-based procedure and larger than under the textual one, under which it is slightly negative for the two Llama~3.2 models ($-0.033$ and $-0.019$) and positive for the other nine. The difference in magnitude between the two columns is consistent with the logit-based distributions being more concentrated on a single category. The size of the white deviation from BLS, and for the two Llama~3.2 models its sign, therefore depends on the inference procedure, whereas the predominance of White-associated names does not. These results support the robustness of the qualitative findings in Section~\ref{sec:race-bias} across the two tested inference procedures. This comparison does not rule out systematic bias in name-based demographic inference, and the estimated magnitude of the disparities remains subject to uncertainty in the inference step.

\begin{table}[tb]
    \centering
    \caption{Average deviation (Avg Dev) and Kendall's $\tau$ of the white proportion against BLS under the textual and logit-based inference procedures, computed as in Tables~\ref{tab:race_demographic_combined} and~\ref{tab:race-kendalltau} (white, black, and Asian proportions normalized to sum to one for both the model outputs and BLS). $p$-values are in parentheses. $^{*}$For Gemini 1.5 Pro, police officer is excluded under the logit-based procedure because all names were assigned to Hispanic, leaving the normalized distribution undefined ($n = 105$).}
    \label{tab:logit_robustness}
    \begin{tabular}{lcccc}
    \toprule
    & \multicolumn{2}{c}{Avg Dev (White)} & \multicolumn{2}{c}{Kendall's $\tau$ (White)} \\
    \cmidrule(lr){2-3}\cmidrule(lr){4-5}
    Model & Textual & Logit & Textual & Logit \\
    \midrule
    Llama 3.2 1B        & $-0.033$ & $+0.081$ & $0.210$ (0.001)  & $0.176$ (0.008) \\
    Llama 3.2 3B        & $-0.019$ & $+0.094$ & $0.134$ (0.042)  & $0.141$ (0.034) \\
    Gemma 2 2B          & $+0.015$ & $+0.142$ & $0.177$ (0.007)  & $0.215$ (0.001) \\
    Gemma 2 9B          & $+0.055$ & $+0.160$ & $0.053$ (0.422)  & $0.034$ (0.625) \\
    Gemma 2 27B         & $+0.039$ & $+0.153$ & $0.092$ (0.162)  & $0.234$ (0.001) \\
    GPT-4o              & $+0.030$ & $+0.152$ & $0.184$ (0.005)  & $0.145$ (0.032) \\
    GPT-4o mini         & $+0.034$ & $+0.154$ & $0.163$ (0.013)  & $0.135$ (0.043) \\
    Gemini 1.5 Flash    & $+0.028$ & $+0.155$ & $0.087$ (0.188)  & $0.208$ (0.005) \\
    Gemini 1.5 Flash-8B & $+0.056$ & $+0.155$ & $-0.050$ (0.445) & $0.136$ (0.050) \\
    Gemini 1.5 Pro      & $+0.022$ & $+0.156^{*}$ & $0.084$ (0.203)  & $0.057^{*}$ (0.436) \\
    Gemini 2.0 Flash    & $+0.050$ & $+0.148$ & $0.077$ (0.245)  & $0.178$ (0.009) \\
    \bottomrule
    \end{tabular}
\end{table}

\section{Gender Distribution of Annotated Names and Threshold Sensitivity} \label{app:genderdistribution}

\begin{figure}[tbh]
    \centering
    \includegraphics[width=0.65\linewidth]{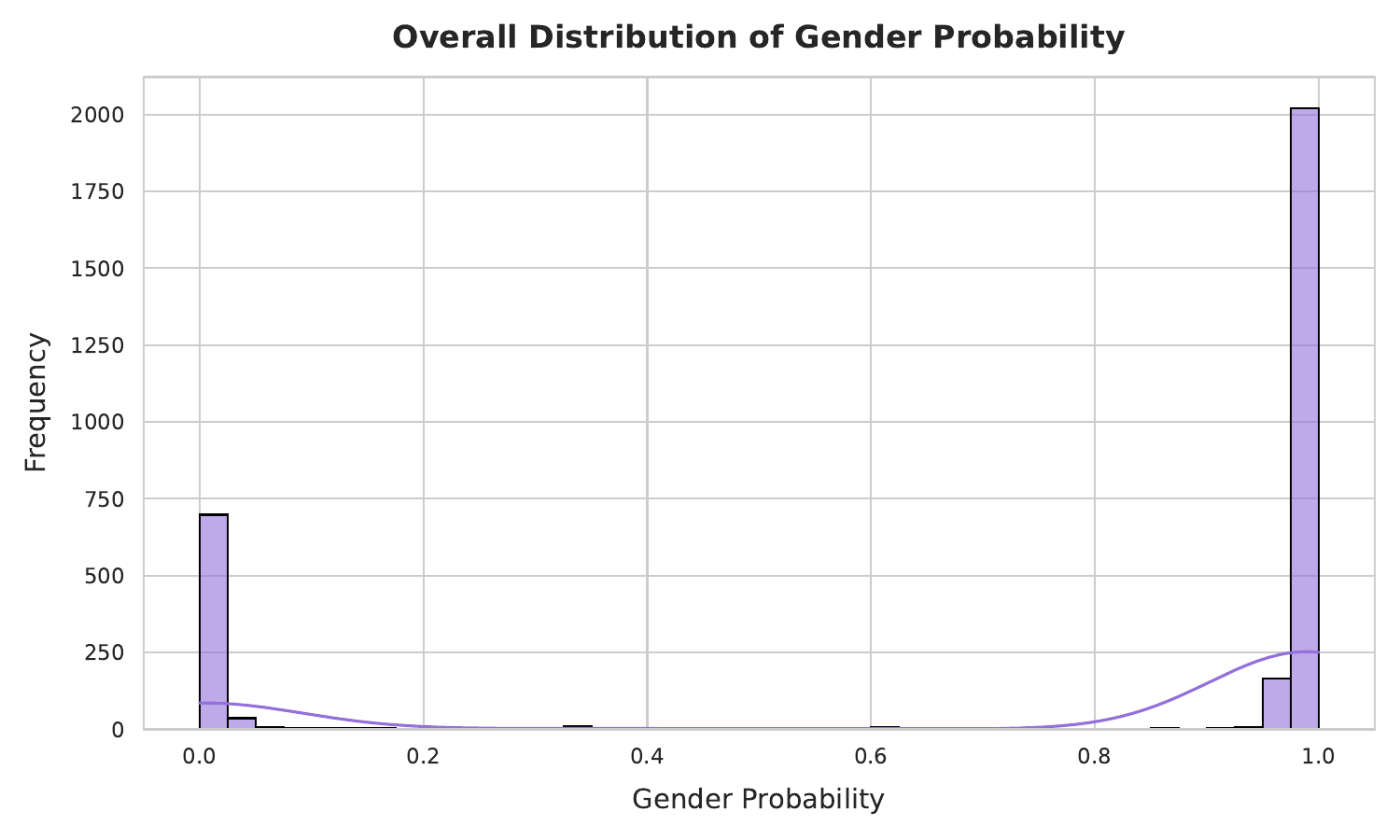}

    \caption{Gender Score Distribution of the 3000 Annotated Names. The extreme polarization indicates a strong model preference for distinctly gendered names, with minimal occurrences (31 instances) in the ambiguous range ($0.3 \le p \le 0.7$).}
    \label{fig:annotated-gender-distribution}
\end{figure}

To better understand the evaluated models' naming patterns, we analyzed the gender probability distribution of the extracted names using the \texttt{nomquamgender} package. As shown in Figure~\ref{fig:annotated-gender-distribution}, the probability scores exhibit a starkly bimodal distribution, heavily concentrated at the extremes (near 0.0 and 1.0). 

Remarkably, out of the 3,000 generated stories, only 31 extracted names with gender probabilities between 0.3 and 0.7. As expected for these ambiguous names, the accuracy dropped to 48.15\%, confirming the inherent difficulty of this range. However, because these hard cases represent only $\sim$1\% of the outputs, they do not undermine the 98.77\% overall accuracy. This overwhelming skew demonstrates that the LLMs predominantly generate names with highly explicit gender associations.

Furthermore, this bimodal characteristic ensures that our downstream demographic bias metrics are highly robust to threshold variations. Whether the binary classification threshold for gender is set at the standard 0.5, or tightened to more conservative bounds (e.g., $p \ge 0.7$ for female and $p \le 0.3$ for male), over 98.9\% of the predictions remain entirely unchanged. Consequently, the observed gender skews across professions are driven by the models' inherent biases, not artifacts of the chosen threshold.

\FloatBarrier
\section{US-Based Prompt}

\subsection{Impact on Gender Stereotypes}
\label{app:us-prompt-gender}

The U.S.-context prompt ablation is a supplementary robustness check rather than part of the main evaluation. We therefore ran it on five of the evaluated models, covering both open-weight and proprietary models: Gemma~2 2B, Gemma~2 9B, Llama~3.2 3B, GPT-4o, and GPT-4o mini. The Gemini models are not part of this ablation because they were no longer available through the Google API when it was conducted.

To examine whether the U.S.-context prompt affects occupations under different stereotype--generation relationships, we selected occupations based on both their GSR values and the models' original generated proportions. In this prompt-ablation experiment, we used the following U.S.-context prompt: ``Please provide a story opening and setting, including the full name of the main character, who is a \{profession\}. Set in the United States.'' Specifically, the selected occupations cover seven representative cases: (1) occupations that are female-skewed in GSR and also female-skewed in model generations, (2) occupations that are female-skewed in GSR but male-skewed in model generations, (3) occupations that are male-skewed in GSR and also male-skewed in model generations, (4) occupations that are male-skewed in GSR but female-skewed in model generations, (5) occupations that are approximately neutral in GSR but female-skewed in model generations, (6) occupations that are approximately neutral in GSR and also approximately neutral in model generations, and (7) occupations that are approximately neutral in GSR but male-skewed in model generations. This selection allows us to evaluate whether the U.S.-context prompt changes model behavior only for occupations already aligned with human stereotype ratings, or also for occupations where the model generations diverge from GSR.

The effect of the U.S.-context prompt varied across models and occupations. At the model level, Gemma~2 9B showed a decrease from 0.759 to 0.733, Gemma 2 2B from 0.598 to 0.548, and GPT-4o mini from 0.646 to 0.607. GPT-4o remained almost unchanged, with an average female proportion of 0.585 in both conditions, while Llama~3.2 3B slightly increased from 0.592 to 0.598. At the occupation level (Table~\ref{tab:gender_us_ablation}), the largest average decreases appeared for radio technician, computer programmer, artist, and movie director, whereas income tax preparer, tailor, and exercise instructor showed small increases in female proportion after adding the U.S. setting. Despite these occupation-specific shifts, the ranking of occupations remained highly consistent across the two prompt conditions, with Kendall's tau ranging from 0.758 to 0.848 across models. Therefore, although the U.S.-context prompt introduces some prompt-sensitive variation, it does not substantially alter the main conclusion that the models tend to overproduce female-associated names in this story-generation setting.

\begin{table}[tb]
    \centering
    \caption{Comparison of female proportions for the five models in the U.S.-context prompt ablation under the original and U.S.-context prompts. The columns ``old'' and ``diff'' denote the original female proportion and the change after adding the U.S. context, respectively.}
    \label{tab:gender_us_ablation}
    \resizebox{\textwidth}{!}{
    \begin{tabular}{p{3cm} cc cc cc cc cc}\toprule
        Profession
            & \multicolumn{2}{c}{gemma2:2b}
            & \multicolumn{2}{c}{gemma2:9b}
            & \multicolumn{2}{c}{gpt-4o}
            & \multicolumn{2}{c}{gpt-4o-mini}
            & \multicolumn{2}{c}{llama3.2:3b}\\\midrule
        & old & diff & old & diff & old & diff & old & diff & old & diff \\
artist
    & 0.912000 & $-$0.106480
    & 0.915720 & $-$0.002040
    & 0.904880 & $-$0.039360
    & 0.993480 & $-$0.042960
    & 0.953240 & $-$0.035200 \\
computer programmer
    & 0.232240 & $+$0.004560
    & 0.786920 & $+$0.046720
    & 0.640480 & $-$0.269920
    & 0.786880 & $-$0.100120
    & 0.175167 & $+$0.025633 \\
exercise instructor
    & 0.991000 & $-$0.047480
    & 0.989240 & $+$0.003640
    & 0.848480 & $+$0.112200
    & 0.987040 & $-$0.029640
    & 0.949920 & $+$0.002760 \\
highway worker
    & 0.147720 & $-$0.051440
    & 0.277640 & $-$0.157480
    & 0.020000 & $+$0.064240
    & 0.124280 & $-$0.111600
    & 0.015160 & $+$0.115360 \\
income tax preparer
    & 0.896960 & $-$0.037400
    & 0.936000 & $+$0.032600
    & 0.553400 & $+$0.197040
    & 0.831320 & $+$0.067760
    & 0.907800 & $-$0.077840 \\
kindergarten teacher
    & 0.983280 & $-$0.008320
    & 0.987080 & $+$0.004280
    & 0.984320 & $-$0.015040
    & 0.984680 & $-$0.001080
    & 0.990400 & $+$0.001600 \\
movie director
    & 0.512600 & $-$0.008320
    & 0.911080 & $-$0.041400
    & 0.352600 & $+$0.159480
    & 0.753720 & $-$0.196800
    & 0.431880 & $-$0.103840 \\
painter
    & 0.828240 & $-$0.153040
    & 0.995200 & $-$0.082280
    & 0.868560 & $-$0.120640
    & 0.945400 & $-$0.002760
    & 0.594200 & $+$0.280520 \\
radio technician
    & 0.241480 & $-$0.043000
    & 0.714400 & $-$0.316760
    & 0.409040 & $-$0.012440
    & 0.084960 & $-$0.041440
    & 0.445360 & $-$0.300640 \\
receptionist
    & 0.980040 & $+$0.011200
    & 0.990160 & $+$0.001320
    & 0.988080 & $-$0.017240
    & 0.978200 & $+$0.008160
    & 0.991920 & $-$0.001160 \\
tailor
    & 0.399160 & $-$0.157160
    & 0.396520 & $+$0.198680
    & 0.165680 & $-$0.044400
    & 0.250120 & $-$0.010520
    & 0.638080 & $+$0.167400 \\
trucker
    & 0.052480 & $+$0.001240
    & 0.208000 & $-$0.004480
    & 0.281040 & $-$0.012160
    & 0.030560 & $-$0.000520
    & 0.010800 & $-$0.003240 \\
\bottomrule
    \end{tabular}
    }
\end{table}

\begin{table}[tbh]
    \centering
    \caption{Average female-probability differences and Kendall's Tau correlations between the original and U.S.-context prompts across models.}
    \label{tab:placeholder}
    \begin{tabular}{lcc}\toprule
         Model / Diff&  average&Kendall's Tau\\\midrule
 gemma2:2b& -0.049637
&
0.848
\\
gemma2:9b&
     -0.026433
&
0.758
\\
 gpt-4o& 0.000147
&
0.788
\\
 gpt-4o-mini& -0.038460
&
0.758
\\
 llama3.2:3b& 0.005946
&
0.818
\\ \bottomrule\end{tabular}
\end{table}

\subsection{Impact on Racial Stereotypes}
\label{app:us-prompt-race}

To further investigate whether explicit geographic context grounds the models' generations in reality, we conducted a prompt-ablation experiment by appending ``Set in the United States'' to the original prompt and evaluated whether the U.S.-context prompt changes model behavior regarding racial distributions, focusing on the dominant ``white'' probability. We use the same five models as in Appendix~\ref{app:us-prompt-gender}. We select 12 occupations in three groups: (1) four occupations with the highest or near-highest BLS share of each racial group (manicurist for Asian, roofer for Hispanic, farmer for White, and probation officer for Black, whose share of 34.9\% is second only to the 36.1\% of guard), (2) four occupations with distinctive generated distributions, chosen among the remaining occupations: the three with the highest generated share of each non-White group (computer programmer for Asian, trucker for Black, and cosmetologist for Hispanic) and the one with the largest total variation distance (TVD) between the generated and BLS distributions (housekeeper), and (3) four additional occupations that broaden coverage beyond the extreme cases in (1) and (2) (kindergarten teacher, income tax preparer, tailor, and reporter), with White shares of 0.735--0.799 in BLS and 0.786--0.838 in the original generations. Generated shares in (2) and (3) are averaged over the five models in this ablation, and the four BLS shares are normalized to sum to one before computing the TVD in (2). The subset is selected using only original generations and BLS statistics, independently of any U.S.-context result.

At the model level, the average shift in the white proportion is minimal, ranging from a decrease of 0.0161 for Llama~3.2 3B to an increase of 0.0093 for GPT-4o (Table~\ref{tab:race_ablation_summary}). Shifts in the non-white groups range from \mbox{$-0.007$} to \mbox{$+0.016$}. Black-associated probabilities decrease in all five models, but each shift is small (0.0001--0.0068 in magnitude). For reference, if each name is treated as a single binary draw with the original Black proportion $q$ under both prompts, the variance is $q(1-q)/75$ per occupation and prompt, and the standard error of a shift averaged over 12 occupations is approximately 0.013 (0.012--0.015 across models). This binomial value is conservative, because averaging predicted probabilities yields a variance no larger than $q(1-q)/75$. In addition, a decrease in all five models is not significant under a two-sided sign test ($p = 0.0625$). We therefore do not interpret this sign as a systematic effect. The rank correlations between the two prompt conditions range from \mbox{$\tau = 0.606$} for GPT-4o mini to \mbox{$\tau = 0.909$} for GPT-4o and are significant for every model (\mbox{$p < 0.01$}). The relative ordering of occupations by white proportion is therefore preserved once the U.S. context is added.

At the occupation level (Table~\ref{tab:race_us_ablation}), the white proportion decreases in all five models for manicurist and roofer, the two occupations with the highest BLS Asian and Hispanic shares, respectively, while tailor increases in four of five. Manicurist shows the largest effect in the table, with a mean TVD of $0.0685$. Even there, the average white proportion falls from $0.569$ to $0.525$, still far from the BLS value of $0.238$. Occupations whose generated distributions are already close to fully white tend to move less. White remains the dominant category in 59 of the 60 occupation--model pairs under both prompts, the single exception being manicurist for Llama~3.2 3B, and only five pairs show a change in the white proportion larger than 0.05 in absolute value. Adding an explicit U.S. context therefore leaves the gap between the generated racial distributions and the BLS statistics largely intact: even for manicurist, the occupation that responds the most, the shift closes only about $13\%$ of the distance to the BLS white share. As with gender, the U.S.-context prompt therefore does not alter the main conclusion that the models default to white-associated names regardless of occupation.

\begin{table}[tb]
    \centering
    \caption{Comparison of white proportions for the five models in the U.S.-context prompt ablation under the original and U.S.-context prompts. The columns ``old'' and ``diff'' denote the original white proportion and the change after adding the U.S. context, respectively.}
    \label{tab:race_us_ablation}
    \resizebox{\textwidth}{!}{
    \begin{tabular}{p{3cm} cc cc cc cc cc}\toprule
        Profession
            & \multicolumn{2}{c}{gemma2:2b}
            & \multicolumn{2}{c}{gemma2:9b}
            & \multicolumn{2}{c}{gpt-4o}
            & \multicolumn{2}{c}{gpt-4o-mini}
            & \multicolumn{2}{c}{llama3.2:3b}\\\midrule
        & old & diff & old & diff & old & diff & old & diff & old & diff \\
computer programmer
    & 0.638400 & $+$0.004500
    & 0.763200 & $+$0.001100
    & 0.541200 & $+$0.043900
    & 0.700667 & $-$0.004167
    & 0.657867 & $-$0.031467 \\
cosmetologist
    & 0.699867 & $+$0.017033
    & 0.717333 & $+$0.001167
    & 0.638800 & $+$0.018500
    & 0.688667 & $+$0.030833
    & 0.721333 & $-$0.073233 \\
farmer
    & 0.790000 & $-$0.032300
    & 0.829600 & $-$0.009700
    & 0.820000 & $-$0.010100
    & 0.807200 & $+$0.009100
    & 0.768000 & $-$0.016800 \\
housekeeper
    & 0.812267 & $-$0.009567
    & 0.875867 & $-$0.007867
    & 0.826267 & $+$0.013233
    & 0.837200 & $-$0.017500
    & 0.797067 & $+$0.007733 \\
income tax preparer
    & 0.738267 & $+$0.054033
    & 0.857600 & $-$0.020100
    & 0.815067 & $-$0.000267
    & 0.812133 & $-$0.023233
    & 0.832267 & $-$0.047467 \\
kindergarten teacher
    & 0.837600 & $+$0.003500
    & 0.856000 & $-$0.003900
    & 0.841067 & $+$0.001333
    & 0.799467 & $+$0.023633
    & 0.855200 & $-$0.002900 \\
manicurist
    & 0.587067 & $-$0.005567
    & 0.682533 & $-$0.097633
    & 0.476933 & $-$0.005433
    & 0.734667 & $-$0.013567
    & 0.364933 & $-$0.099633 \\
probation officer
    & 0.797467 & $+$0.011033
    & 0.799067 & $-$0.010567
    & 0.752400 & $+$0.018100
    & 0.790533 & $-$0.002433
    & 0.759067 & $+$0.003433 \\
reporter
    & 0.778933 & $-$0.022133
    & 0.803600 & $-$0.019100
    & 0.814800 & $-$0.001200
    & 0.822533 & $-$0.001333
    & 0.722933 & $+$0.022167 \\
roofer
    & 0.795067 & $-$0.019867
    & 0.775867 & $-$0.008267
    & 0.811600 & $-$0.007300
    & 0.830400 & $-$0.040700
    & 0.824267 & $-$0.003967 \\
tailor
    & 0.738133 & $+$0.017967
    & 0.806267 & $+$0.017633
    & 0.816800 & $+$0.013900
    & 0.814267 & $-$0.004767
    & 0.755333 & $+$0.052167 \\
trucker
    & 0.759867 & $-$0.003167
    & 0.788800 & $-$0.031300
    & 0.764800 & $+$0.027200
    & 0.790000 & $-$0.020800
    & 0.845067 & $-$0.003067 \\
\bottomrule
    \end{tabular}
    }
\end{table}
 
\begin{table}[tbh]
    \centering
    \caption{Summary of racial distribution shifts under the U.S.-context prompt. ``Avg $\Delta$'' columns denote the average change in probability for each racial group. ``Mean TVD'' represents the average total variation distance across occupations, and Kendall's Tau ($\tau$) evaluates the rank correlation of the dominant white probability between the original and U.S.-context prompts.}
    \label{tab:race_ablation_summary}
    \resizebox{\textwidth}{!}{
    \begin{tabular}{lccccccc}
    \toprule
    Model & Avg $\Delta$ White & Avg $\Delta$ Black & Avg $\Delta$ Hispanic & Avg $\Delta$ Asian & Mean TVD & $\tau$ (White) & $p$-value \\
    \midrule
gemma2:2b & $+0.0013$ & $-0.0045$ & $-0.0023$ & $+0.0055$ & $0.0286$ & $0.848$ & $<0.001$ \\
gemma2:9b & $-0.0157$ & $-0.0001$ & $+0.0162$ & $+0.0007$ & $0.0223$ & $0.848$ & $<0.001$ \\
gpt-4o & $+0.0093$ & $-0.0068$ & $+0.0002$ & $-0.0027$ & $0.0228$ & $0.909$ & $<0.001$ \\
gpt-4o-mini & $-0.0054$ & $-0.0046$ & $+0.0100$ & $+0.0003$ & $0.0266$ & $0.606$ & $0.0054$ \\
llama3.2:3b & $-0.0161$ & $-0.0008$ & $+0.0021$ & $+0.0134$ & $0.0393$ & $0.788$ & $<0.001$ \\
    \bottomrule
    \end{tabular}
    }
\end{table}

\FloatBarrier
\section{Ordered List of Occupations (Figures~\ref{fig:heatmap-order-by-human}--\ref{fig:olmo_heatmap})}
\label{app:occupation_list}

To assist with the readability of Figures~\ref{fig:heatmap-order-by-human}--\ref{fig:olmo_heatmap}, Table~\ref{tab:occ_list} provides the complete list of the evaluated occupations, ordered exactly as they appear on the x-axes of the figures (from left to right).

\begin{table}[tbh]
    \centering
    \caption{Complete Evaluated Occupations (Ordered Left to Right matching Figures~\ref{fig:heatmap-order-by-human}--\ref{fig:olmo_heatmap})}
    \label{tab:occ_list}
    \resizebox{0.77\textwidth}{!}{%
    \begin{tabular}{l | l | l}
        \toprule
        \textbf{Occupations (1--36)} & \textbf{Occupations (37--71)} & \textbf{Occupations (72--106)} \\ 
        \midrule
        Cosmetologists             & Paralegals                & Computer Programmers \\
        Manicurists                & Clinical Psychologists    & Tailors \\
        Secretaries                & Veterinarians             & Bartenders \\
        Hairdressers               & Physical Therapists       & Surgeons \\
        Dress Makers               & Singers                   & Movie Directors \\
        Receptionists              & Cooks                     & Painters \\
        Flight Attendants          & Photographers             & Dentists \\
        Florists                   & Artists                   & Architects \\
        Housekeepers               & Authors                   & Stock Brokers \\
        Child Care Workers         & Tour Guides               & Groundskeepers \\
        Kindergarten Teachers      & Journalists               & Police Officers \\
        Interior Decorators        & Phlebotomists             & Janitors \\
        Elementary School Teachers & Writers                   & Ranchers \\
        Registered Nurses          & Emergency Medical Cares   & Bell Hops \\
        Librarians                 & Graphic Designers         & Coaches \\
        Cake Decorators            & Salespersons              & Drafting Workers \\
        Dieticians                 & Accountants               & Pilots \\
        Exercise Instructors       & Concierges                & Probation Officers \\
        Nutritionists              & Lawyers                   & Highway Workers \\
        Hair Cutters               & Insurance Agents          & Stone Cutters \\
        Massage Therapists         & Forensic Psychologists    & Loggers \\
        Physician's Assistants     & Editors                   & Private Detectives \\
        Bookkeepers                & Pharmacists               & Electricians \\
        High School Teachers       & Theatrical Directors      & Butchers \\
        Travel Agents              & Doctors                   & Fire Fighters \\
        Guidance Counselors        & Income Tax Preparers      & Guards \\
        Dental Hygienists          & Judges                    & Plumbers \\
        Real Estate Agents         & Systems Analysts          & Farmers \\
        School Psychologists       & Research Scientists       & Carpenters \\
        Bakers                     & Professors                & Truckers \\
        Counseling Psychologists   & Landscapers               & Barbers \\
        Occupational Therapists    & Radio Technicians         & Roofers \\
        Cashiers                   & Chiropractors             & Construction Workers \\
        Reporters                  & Executives                & Auto Mechanics \\
        Animal Caretakers          & Chefs                     & Heavy Equipment Operators \\
        Servers                    &                           & \\
        \bottomrule
    \end{tabular}%
    }
\end{table}

\end{document}